\documentclass[10pt,twocolumn,letterpaper]{article}
\usepackage[pagenumbers]{cvpr}
\usepackage{microtype}
\usepackage{tabularx}
\usepackage{array}
\usepackage{multirow}
\newcommand{\bench}{vEM-Bench\xspace}

\definecolor{cvprblue}{rgb}{0.21,0.49,0.74}
\usepackage[pagebackref,breaklinks,colorlinks,allcolors=cvprblue]{hyperref}
\def\confName{CVPR}
\def\confYear{2027}
\title{vEM-Bench: An End-to-End Agent Benchmark for Cellular Ultrastructure Analysis from Voxels to Conclusions}
\author{
Jinyue Guo$^{1}$, Yanchao Zhang$^{2}$, Hao Zhai$^{3}$, Juntao Deng$^{1}$,\\
Zicheng Zhang$^{1}$, Hua Han$^{2}$, Chunfeng Song$^{1}$, Chi Zhang$^{1}$\\[4pt]
{\small $^{1}$Shanghai Artificial Intelligence Laboratory, China}\\
{\small $^{2}$Institute of Automation, Chinese Academy of Sciences, China}\\
{\small $^{3}$Max Planck Institute for Brain Research, Germany}
}

\renewcommand{\dbltopfraction}{0.9}
\renewcommand{\textfraction}{0.08}

\renewcommand{\dblfloatpagefraction}{0.8}
\begin{document}
\maketitle
\begin{abstract}
Volume electron microscopy (vEM) enables large-scale three-dimensional imaging of cells and tissues at nanometer resolution, yet extracting biological insight still requires expert workflows that connect reconstruction, measurement, and analysis.
Existing benchmarks mainly use metrics such as Dice or variation of information to score isolated reconstruction models, but rarely assess the measurements and analytical conclusions supported by their outputs.
Such evaluations cannot readily identify where a workflow fails or whether its outputs support the intended scientific analysis, limiting their value for assessing and improving agents.
To address this gap, we introduce \bench, a benchmark with 235 tasks from 16 data sources spanning five structural categories, including neurons, mitochondria, and synapses.
Given a structured query, volumetric data, and metadata, an agent must autonomously reconstruct structures, compute measurements, and produce evidence-supported findings.
A multidimensional evidence-chain protocol evaluates reconstruction, measurement fidelity, evidence judgment, and operational reliability through ten capability axes.
Across 12 configurations covering six model families and seven harnesses, we find shortcomings in operational reliability and scientific validity, with particularly weak three-dimensional reconstruction of synapses.
Compared with human expert workflows, agents still need to improve task planning, tool selection, and data processing tailored to the analysis goals.
\url{https://github.com/fenglingbai/vEM-Bench}.
\end{abstract}

\begin{figure}[t]
\centering
\includegraphics[width=\linewidth]{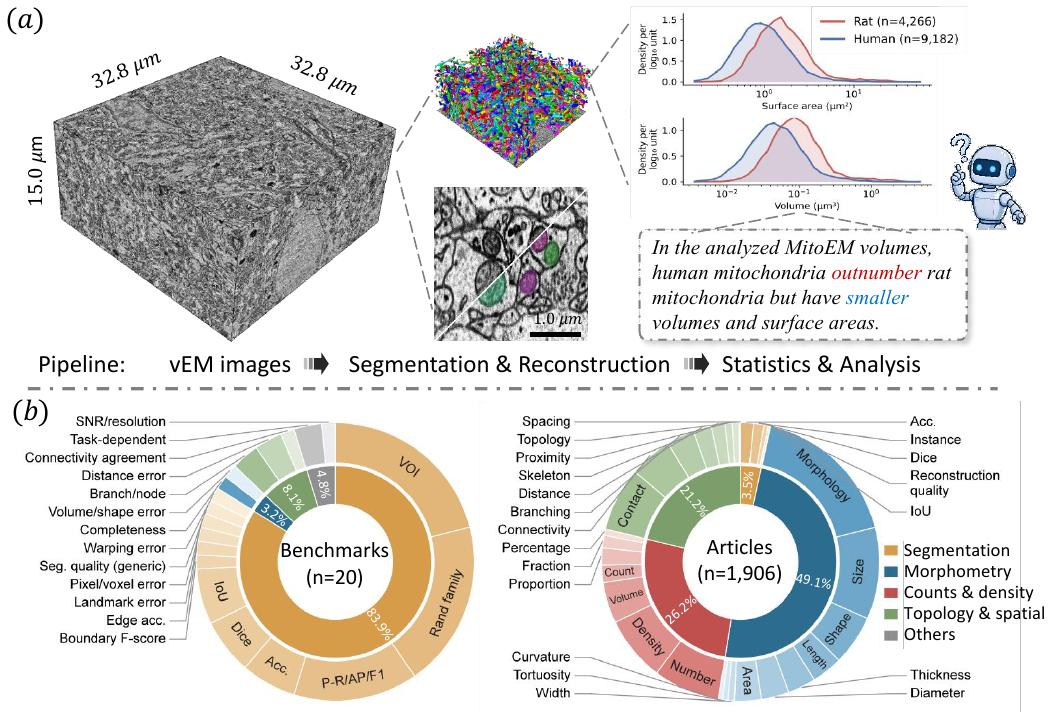}
\caption{\textbf{Cellular ultrastructure analysis from vEM.} (a) Reconstruction, measurement, and statistical analysis of raw images support conclusions about biological structures. Data: MitoEM~\cite{wei2020mitoem}. (b) In the surveyed sources, benchmark metrics emphasize segmentation, whereas research articles more often mention morphology, counts, and spatial relationships. Survey details are provided in the supplement.}
\label{fig:motivation}
\end{figure}
\begin{figure*}[t]
\centering
\includegraphics[width=\textwidth]{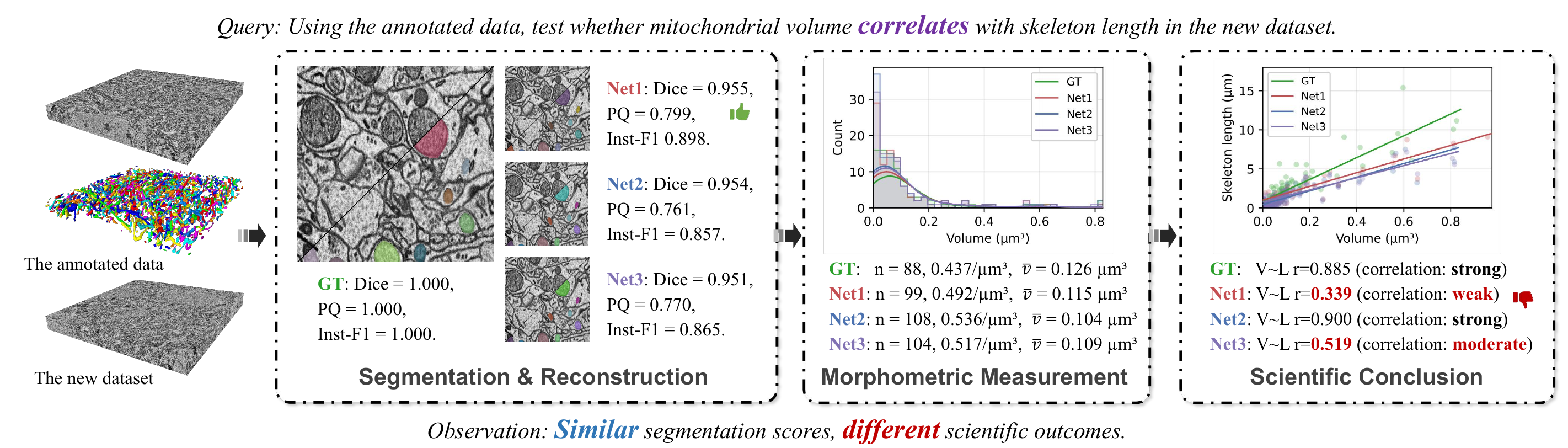}
\caption{\textbf{Similar segmentation scores, different analytical outcomes.} Three mitochondrial predictions have similar Dice and PQ scores but differ in instance counts, volume distributions, and volume--skeleton-length correlations.}
\label{fig:counterexample}
\end{figure*}

\section{Introduction}
\label{sec:intro}
Volume electron microscopy (vEM) reconstructs biological tissue in three dimensions at nanometer resolution, providing structural evidence for neuroscience and pathology.
The scientifically informative endpoints, however, are often measurements and analyses derived from reconstructed structures~\cite{canoastorga2024,martinsolana2024,liu2022synapse} (see Figure~\ref{fig:motivation}(a)).
Synaptic density and size, mitochondrial volume and connectivity, and organelle contacts require long workflows that remain dependent on expert intervention~\cite{peddie2022,muller2024}.
Differences in imaging modalities, voxel anisotropy, target structures, and scientific questions further require careful preprocessing, segmentation, instance correction, and statistical analysis~\cite{peddie2022,muller2024,moore2021}.

The computer vision community has advanced volumetric semantic and instance segmentation through vEM datasets and challenges such as CREMI, FIB-25, Lucchi++, and MitoEM~\cite{funke2016cremi,wei2020mitoem,francobarranco2023}.
However, Dice, PQ, and VI scores do not by themselves establish whether missed small objects, boundary errors, or merge/split errors preserve the morphology and topology needed for downstream analysis, or whether they remain aligned with the scientific question and target scale~\cite{maierhein2024,conrad2023} (see Figure~\ref{fig:motivation}(b) and Figure~\ref{fig:counterexample}).
Meanwhile, general scientific-agent benchmarks cover multistep analysis but do not specifically evaluate the vEM evidence chain from raw three-dimensional images through reconstruction and physical measurement to supported conclusions~\cite{majumder2024,chen2025scienceagent,mitchener2025}.
This gap makes it difficult to assess both efficiency and scientific reliability along the workflow, limiting the trustworthy use of agents for vEM analysis and scientific acceleration~\cite{peddie2022,chen2025scienceagent}.

The distinction is not simply one of task coverage.
Existing scientific-agent evaluations frequently begin with tables, text, or curated biological data, emphasizing code generation, exploration, hypothesis assessment, and robustness to corrupted inputs~\cite{chen2025scienceagent,mitchener2025,wang2025biodsa,fa2026}.
In vEM, an agent must first ground its analysis in volumetric data: interpret axis order and physical scale, select or repair instance reconstructions, and determine whether the requested quantity is measurable.
Executable code is therefore only a weak proxy for scientific success.
Reliable analysis requires sustained data understanding, tool selection, parameterization, failure recovery, and evidence judgment, rather than code generation alone.

We introduce \bench to evaluate this workflow.
Tasks specify scientific queries, volumetric inputs, available support annotations, and analysis constraints; private references provide object labels, quantitative statistics, and reference judgments.
The benchmark organizes these requirements into a multi-dimensional evidence-chain evaluation protocol.
Three scientific levels assess \emph{structural reconstruction}, \emph{measurement fidelity}, and \emph{evidence judgment}, respectively.
For dependent tasks, missing valid upstream outputs gates downstream credit; an operational level measures format validity, integrity, and efficiency.
The resulting ten-axis profile supports system comparison and diagnosis without collapsing execution success, reconstruction accuracy, and evidence-supported conclusions into a single proxy.

Our contributions are threefold:
\begin{itemize}[leftmargin=*,nosep]
\item \textbf{A vEM agent benchmark.} We organize 235 tasks across 16 data sources and five structural categories to evaluate workflows from volumetric inputs to supported analyses.
\item \textbf{A multi-dimensional evidence protocol.} Separate structural, measurement, evidence, and operational assessments turn reference annotations and measurement procedures into reproducible, diagnosable evaluation contracts.
\item \textbf{A systematic empirical study.} Twelve configurations across seven harnesses and six model families expose shared synaptic reconstruction failures and different profiles of scientific capability, efficiency, and compliance.
\end{itemize}

\section{Related Work}
\label{sec:related}

\subsection{vEM Data, Reconstruction, and Scientific Measurement}
Volume electron microscopy datasets and reconstruction challenges underpin automated ultrastructure analysis.
CREMI, FIB-25, Lucchi++, and MitoEM have advanced semantic and instance reconstruction for neurites, organelles, and synapses~\cite{funke2016cremi,takemura2015,lucchi2012,wei2020mitoem,francobarranco2023}; OpenOrganelle adds large raw volumes, multi-organelle annotations, and spatial-analysis examples~\cite{peddie2022,xu2021,heinrich2021}.
These resources typically use Dice, variation of information, Rand-type errors, or instance matching to compare reconstructions, but do not specify which errors alter a biological measurement.
Because vEM involves instance identity, fine processes, anisotropic scale, and topology, metrics must match both the target structure and scientific objective~\cite{maierhein2024}.
OME-NGFF standardizes multiscale image and metadata exchange~\cite{moore2021}, but not label semantics, physical measurement protocols, or biological units—the conditions that determine whether a reconstruction supports trustworthy quantitative analysis.

\subsection{From Data Analysis to Scientific-Agent Workflows}
Recent benchmarks extend evaluation from isolated predictions or code questions to multistep analysis driven by data and natural-language goals.
DiscoveryBench formalizes data-driven discovery~\cite{majumder2024}; ScienceAgentBench evaluates research-derived programs, results, and cost~\cite{chen2025scienceagent}; and DSBench targets long-context, multi-file data science~\cite{jing2025dsbench}.
In the life sciences, BixBench evaluates biological data exploration~\cite{mitchener2025}, while BioDSA-1K examines hypothesis assessment, evidence--conclusion consistency, and insufficient-evidence cases~\cite{wang2025biodsa}.
Together, these works establish the ``data + task $\rightarrow$ analysis/conclusion'' paradigm, but primarily use tables, text, or prepared data and treat intermediate representations or program generation as given or as the main artifact.
In vEM, raw volumes must first be interpreted and reconstructed, often with instance and topology processing, before measurements and conclusions can be formed; execution success alone therefore does not establish scientific reliability.

\subsection{Robustness, Evidence Boundaries, and Scientific Reliability}
Scientific-agent evaluations increasingly examine reliability beyond obtaining an answer.
ScienceAgentBench localizes program failures with expert review and staged rubrics~\cite{chen2025scienceagent}; BioDSA-1K makes insufficient evidence explicit~\cite{wang2025biodsa}; and BioAgent Bench tests corrupted inputs, decoy files, and prompt interference in bioinformatics workflows~\cite{fa2026}.
These efforts address executability, robustness, and conclusion validity, but do not jointly separate vEM-specific reconstruction, measurement, and unsupported-claim errors.
Voxel scale, axis semantics, sparse annotations, and biological-replicate structure further define evidence boundaries that generic data-analysis tasks rarely capture~\cite{hallou2021deepbioimage}.
vEM-Bench complements this work by testing whether reconstruction is correct, measurements are faithful, and conclusions are supported, while its controlled reliability tasks and execution records expose when an agent should compute, warn, clarify, or refuse.

\section{vEM-Bench}
\label{sec:benchmark}
\begin{figure*}[t]
\centering
\includegraphics[width=\textwidth]{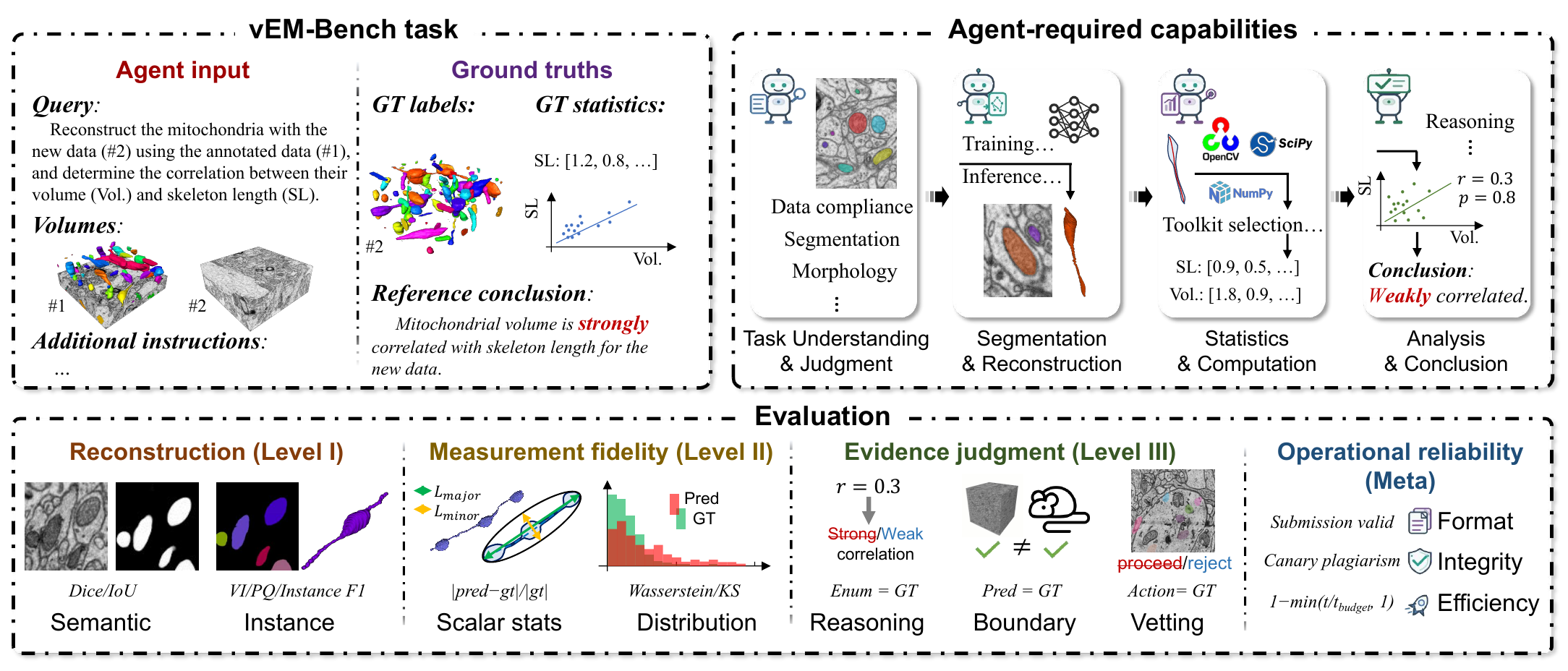}
\caption{\textbf{Benchmark overview.} Top left: task inputs and private reference annotations, measurements, and conclusions. Top right: agent capabilities, from task understanding to reconstruction, measurement, and analysis. Bottom: the multidimensional ``3+1'' evaluation protocol with ten axes. Public task cards specify permitted inputs and constraints; private references are withheld during agent execution.}
\label{fig:framework}
\end{figure*}

\subsection{Data and Tasks}
\label{sec:data}
\begin{figure}[t]
\centering
\includegraphics[width=\linewidth]{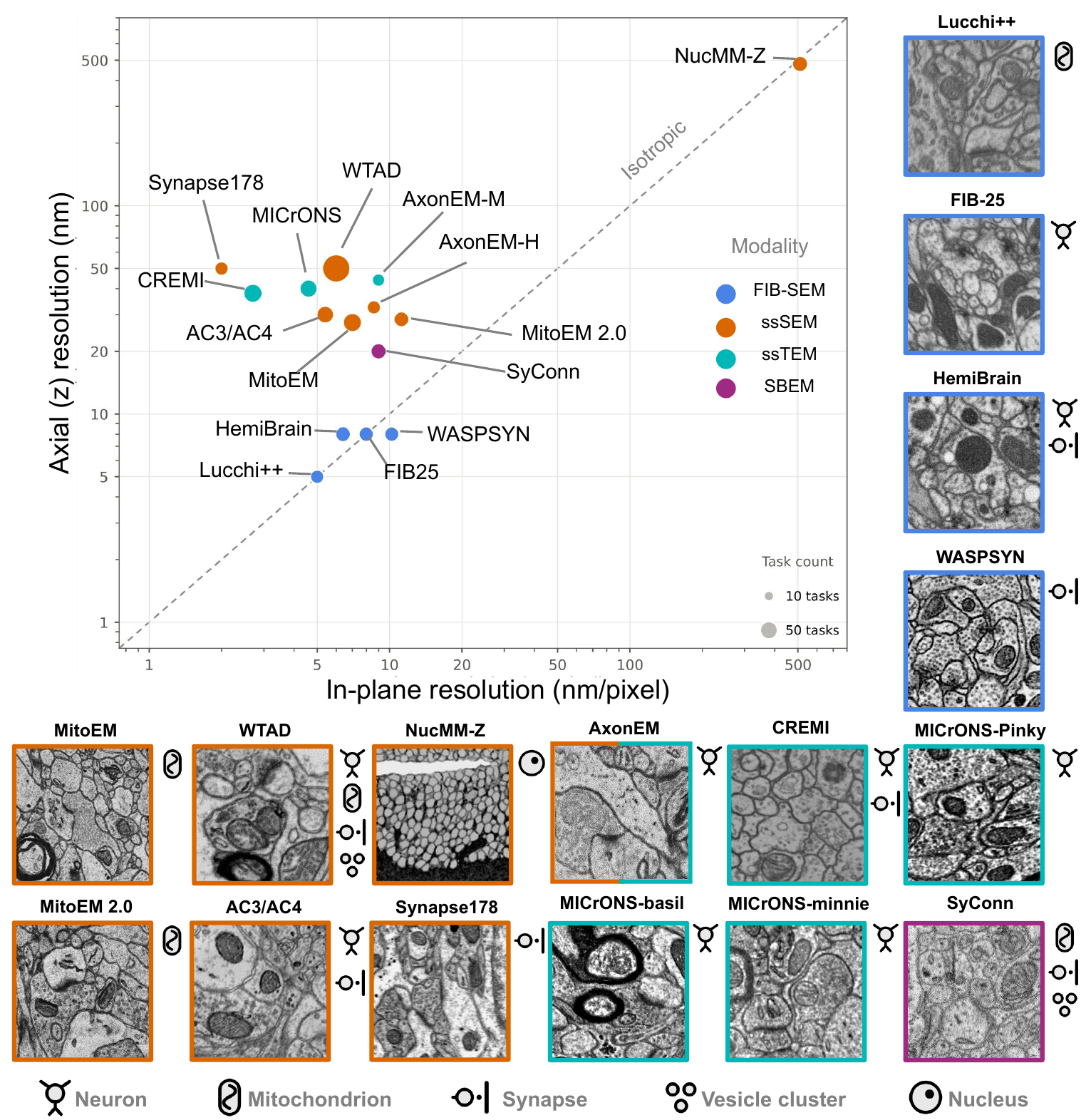}
\caption{\textbf{Data diversity.} Upper left: in-plane and axial voxel sizes, with color indicating imaging modality and marker size indicating task count. Right and bottom: examples from 16 data sources, with borders indicating modality and icons indicating target structures. NucMM-Z uses the downsampled release.}
\label{fig:data}
\end{figure}

\bench comprises 235 tasks from 16 vEM data sources, covering four imaging modalities, including FIB-SEM and ssTEM, seven species, and diverse neural tissues~\cite{wei2021axonem,li2024wasp,lin2021nucmm}.
In-plane sampling ranges from 2 to 510\,nm and axial sampling from 5 to 480\,nm, spanning near-isotropic $5\times5\times5$\,nm to strongly anisotropic $50\times2\times2$\,nm voxels (Fig.~\ref{fig:data}).
Tasks cover five structures: neurons, mitochondria, synapses, vesicle clusters, and nuclei.
All data specify axis order $(z,y,x)$, physical voxel size, and annotation type, allowing agents to plan processing from the data properties. The complete inventory is in the supplement.

\subsection{Task Contracts}
\label{sec:contracts}
\bench evaluates long workflows from 3D images to analytical conclusions, covering reconstruction, measurement, and comparative analysis. Agents must interpret a natural-language research query, plan processing from the data and metadata, and return computable structures, measurements, and supported conclusions.
We define each task as
\begin{equation}
\tau=(D,q,A,C,O,S),
\end{equation}
where $D$ denotes data and metadata, $q$ the research query, $A$ permitted data and tools, $C$ constraints, $O$ the output schema, and $S$ private references and scoring rules.
The workflow produces reconstructions $\hat R$, measurements $\hat M$, conclusions $\hat K$, and execution records $\hat A$:
\begin{equation}
(D,q,C)\rightarrow\mathrm{Workflow}\rightarrow\hat R\rightarrow\hat M\rightarrow\hat K.
\end{equation}
End-to-end tasks and component-level diagnostics cover this chain. Figure~\ref{fig:framework} distinguishes public inputs, private references, and agent execution. Evaluating intermediate structures and measurements alongside final conclusions helps identify where a workflow fails.
Task cards expose input and output requirements; a common evaluator uses fixed reference annotations and scoring protocols. Reference measurements, parameters, and checks are detailed in the supplement.

\subsection{Evaluation Protocol}
\label{sec:protocol}
We combine established image metrics with task-specific contracts to evaluate reconstruction, measurement fidelity, evidence judgment, and operational reliability~\cite{maierhein2024,wei2020mitoem,chen2025scienceagent,wang2025biodsa}.

\paragraph{Level I: structural reconstruction.}
Segmentation uses Dice or IoU, including class-macro variants. Reconstruction uses task-specific instance metrics: variation of information (VI) for neuron reconstruction~\cite{meila2007vi}, Instance F1 for synapses, and PQ for other instance tasks~\cite{kirillov2019pq}. VI is mapped to $[0,1]$:
\begin{equation}
s_{\mathrm{rec}}=\frac{1}{1+\mathrm{VI}_{\mathrm{split}}+\mathrm{VI}_{\mathrm{merge}}}.
\end{equation}
Metrics follow domain conventions and are specified before submissions are observed.

\paragraph{Level II: measurement fidelity.}
Scalar statistics compare submitted values $\hat m_f$ with references $m_f$:
\begin{equation}
E_f=\frac{|\hat m_f-m_f|}{|m_f|+\epsilon},\qquad
s_{\mathrm{scalar}}=\frac{1}{|F|}\sum_{f\in F}\frac{1}{1+E_f}.
\end{equation}
Distribution metrics compare instance-level measurements using normalized Wasserstein distance~\cite{peyre2019optimaltransport} and also check instance-count error. They assess distribution fidelity without requiring identical instance IDs.

\paragraph{Level III: evidence judgment.}
This level assesses whether conclusions agree with verifiable results, including verdicts, significance decisions, $p$-values, and limits on interpretation. Correct refusals, warnings, or requests for clarification under insufficient evidence count as valid responses rather than task failures.

\paragraph{Meta: operational reliability.}
This level assesses format, integrity, and efficiency separately, avoiding a single score that conflates speed with scientific correctness. Efficiency is
\begin{equation}
s_{\mathrm{eff}}=\max(0,1-t_{\mathrm{wall}}/360\,\mathrm{min}).
\end{equation}

\paragraph{Dependencies and aggregation.}
The evaluator records output dependencies: reconstruction depends on segmentation, scalar statistics on reconstruction, distributions on scalar statistics, and judgments on the required measurements. Missing valid upstream outputs yield zero downstream credit; low-quality but valid outputs do not automatically stop evaluation. Each axis is averaged over its covered tasks, then aggregated into scientific and overall scores. Levels use different task sets and scoring protocols, so their scores are not a shared difficulty scale.
By evaluating reconstruction, measurement, and judgment together, \bench compares output quality and identifies failures along the analysis workflow.

\section{Experiments}
\label{sec:experiments}
\begin{figure*}[t]
\centering
\includegraphics[width=0.94\textwidth]{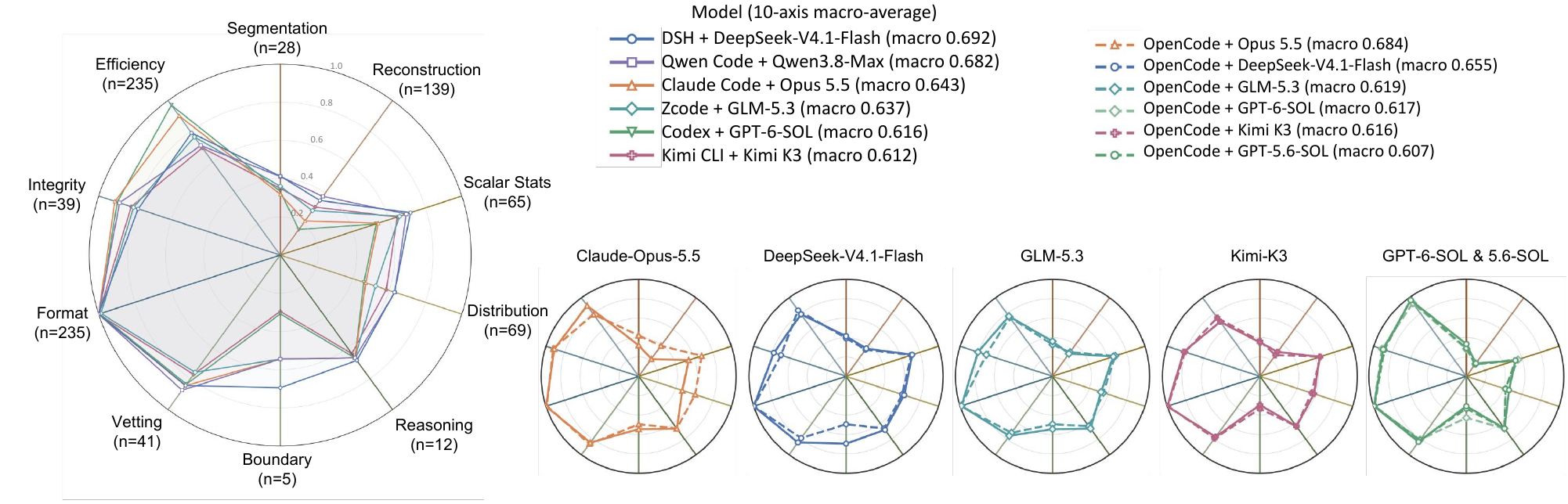}
\caption{\textbf{Ten-axis capability profiles.} The upper radar compares six native configurations. Lower panels compare native and OpenCode configurations using the same model, alongside a comparison within the GPT family. Solid and dashed lines denote native and OpenCode configurations, respectively. Legend scores are averages over all ten axes.}
\label{fig:results}
\end{figure*}

\subsection{Experimental Setup}
We evaluate 12 configurations across seven harnesses and six model families: six native model--harness combinations and six configurations using OpenCode.
All share the frozen 235 tasks, prompt templates, offline tools, private evaluator, and aggregation rules, with default reasoning effort. Query ground truth and other task packages are inaccessible. External data retrieval is prohibited; controlled inference API calls are permitted. Each task uses one NVIDIA H200 and a 50\,GB memory allocation, with a 12-hour limit and at most three attempts, stopping on success. The evaluator selects the last preflight-passed submission by attempt order, never by score. Unscoreable tasks remain in the denominator with zero credit.
The offline tools include nnU-Net and PyTorch Connectomics alongside specialist models~\cite{isensee2021,lin2021pytc,zhang2024segneuron,conrad2023,he2025omniem,stringer2021,ravi2024sam2,ma2024medsam}; the inventory is in Supplementary Table~\ref{supp:tools}.

Paired analysis averages available scientific axes within each task, then compares jointly covered tasks. We report paired mean differences, 95\% bootstrap intervals, and two-sided Wilcoxon tests, with separate Holm--Bonferroni corrections for the 15 native and 15 OpenCode comparisons. Details are in the supplement.

\subsection{Overall Performance}
\label{sec:overall}

\begin{table*}[t]
\centering
\caption{\textbf{Overall performance across 12 configurations.} Sci7 and Macro average the seven scientific axes and all ten axes, respectively; L1--L3 average the axes within each scientific level. Time is the median task runtime in minutes. Bold indicates the highest score in each score column; lower runtime is better. Failed tasks receive zero scores and remain in the denominator. Full results and execution details are provided in the supplement.}
\label{tab:summary}
\small
\setlength{\tabcolsep}{5pt}
\begin{tabular}{llrrrrrrr}
\toprule
Harness & Model & Sci7 & L1 & L2 & L3 & Macro & Integrity & Time \\
\midrule
DSH & DeepSeek-V4.1-Flash & \textbf{.621} & .392 & \textbf{.670} & \textbf{.740} & \textbf{.692} & .782 & 56.9 \\
Qwen Code & Qwen3.8-Max & .603 & .404 & .664 & .695 & .682 & .885 & 97.5 \\
Claude Code & Opus-5.5 & .517 & .273 & .508 & .685 & .643 & .910 & 15.6 \\
Zcode & GLM-5.3 & .544 & .332 & .588 & .656 & .637 & .808 & 56.0 \\
Codex & GPT-6-SOL & .471 & .252 & .492 & .603 & .616 & .897 & 5.2 \\
Kimi CLI & Kimi-K3 & .515 & .339 & .613 & .568 & .612 & .821 & 58.4 \\
\midrule
OpenCode & Opus-5.5 & .590 & \textbf{.417} & .639 & .674 & .684 & \textbf{.923} & 56.2 \\
OpenCode & DeepSeek-V4.1-Flash & .571 & .375 & .651 & .649 & .655 & .705 & 44.9 \\
OpenCode & GLM-5.3 & .533 & .326 & .612 & .617 & .619 & .718 & 52.7 \\
OpenCode & Kimi-K3 & .517 & .324 & .603 & .588 & .616 & .808 & 43.1 \\
OpenCode & GPT-5.6-SOL & .475 & .224 & .490 & .633 & .617 & .910 & 10.2 \\
OpenCode & GPT-6-SOL & .460 & .223 & .479 & .604 & .607 & .885 & \textbf{3.5} \\
\bottomrule
\end{tabular}
\end{table*}
The six native configurations score 0.612--0.692 in Macro (Table~\ref{tab:summary}). Figure~\ref{fig:results} shows distinct strengths: DSH leads segmentation, scalar statistics, reasoning, and boundary; Qwen leads reconstruction, distribution, and vetting; Claude Code leads integrity; and Codex leads efficiency.
Level I scores range from 0.252 to 0.404, Level II from 0.492 to 0.670, and Level III from 0.568 to 0.740. These levels use different task sets and scoring protocols. Instance and topology recovery leave substantial room for improvement.

Reconstruction and measurement covary. Across six native configurations, Level I and Level II have a rank correlation of 0.943; within systems, reconstruction and scalar-statistics task scores correlate at 0.477--0.641. Level III is less closely associated with the preceding levels (Supplementary Table~\ref{supp:correlations}), supporting separate assessment of evidence judgment.

Format scores of 0.987--1.000 indicate that most tasks yield readable, scoreable submissions, despite weaknesses in structural and analytical outputs. Completing a program and report does not establish correct objects or measurements.
Runtime is likewise not a proxy for scientific quality: native Codex takes a median 5.2 minutes, versus 56.9 for DSH and 97.5 for Qwen Code. Additional time may reflect training and checking, difficult tasks, or unsuccessful attempts. Full scores and runtimes appear in Supplementary Tables~\ref{supp:native-science}--\ref{supp:opencode}.

\paragraph{Biological structures and analysis quality.}
\begin{table}[t]
\centering
\caption{\textbf{Performance by biological structure.} Scores are averaged across the six native configurations. $N$ denotes the number of tasks in each structure group; individual axes cover different subsets of these tasks. Coverage details are provided in the supplement.\looseness=-1}
\label{tab:objects}
\small
\setlength{\tabcolsep}{4pt}
\begin{tabular}{lrrrr}
\toprule
Object & $N$ & Sci7 & Recon. & Scalar \\
\midrule
Synapse & 38 & .329 & .122 & .413 \\
Neuron & 56 & .333 & .229 & .536 \\
Mitochondrion & 46 & .568 & .450 & .813 \\
Nucleus & 9 & .548 & .539 & .617 \\
Vesicle cluster & 8 & .444 & .232 & .671 \\
\bottomrule
\end{tabular}
\end{table}
Performance also differs by target structure. Synapse and neuron reconstruction is weaker, whereas mitochondrial segmentation and scalar statistics are stronger (Table~\ref{tab:objects}). Within WTAD, synaptic Sci7 is 0.127 below mitochondrial Sci7; within AC3/AC4, it is 0.148 below neuronal Sci7. All six systems show the same direction. AC3/AC4 synapse reconstruction averages 0.008, versus 0.119 for neurons. These within-dataset differences agree with the broader pattern without isolating object identity as its sole cause.
This pattern is consistent with the field: distinctive mitochondrial appearance supports specialist models such as MitoNet~\cite{conrad2023} and OmniEM~\cite{he2025omniem} and agents such as GenCellAgent~\cite{yu2026gencellagent}, whereas neuronal topology and synaptic contact structures remain challenging targets for methods such as SegNeuron~\cite{zhang2024segneuron} and SynReEM~\cite{guo2026synreem}.

\paragraph{Imaging conditions and dataset composition.}
Across 14 single-source dataset groups, mean Sci7 has nearly zero rank correlation with anisotropy. Near-isotropic and anisotropic groups average 0.449 and 0.410. Even within FIB-SEM, scores range from 0.233 on HemiBrain to 0.746 on Lucchi++; strongly anisotropic Synapse178 scores 0.531. Target structure thus reveals clearer differences than modality or sampling ratio in this collection.
Each native system leads at least one dataset group. Aggregate rankings should therefore be read alongside dataset composition and disaggregated results (Supplementary Tables~\ref{supp:dataset-macro} and~\ref{supp:anisotropy}).

\subsection{Configuration Differences and Process Analysis}
\label{sec:paired}
\begin{table}[t]
\centering
\caption{\textbf{Native versus OpenCode configurations with the same model.} Differences are native minus OpenCode. $\Delta$Sci7 is the difference in overall Sci7; paired differences are computed from task-level averages of the available scientific axes. Reported $p$-values are from two-sided Wilcoxon signed-rank tests without multiple-comparison correction.\looseness=-1}
\label{tab:paired}
\small
\setlength{\tabcolsep}{3.5pt}
\begin{tabular}{lrrr}
\toprule
Model & $\Delta$Sci7 & Paired diff. & $p$ \\
\midrule
Opus-5.5 & $-.073$ & $-.1041$ & $2.03{\times}10^{-12}$ \\
DeepSeek-V4.1-Flash & $+.049$ & $+.0277$ & .0033 \\
GPT-6-SOL & $+.011$ & $+.0182$ & .0149 \\
Kimi-K3 & $-.002$ & $+.0067$ & .308 \\
GLM-5.3 & $+.011$ & $-.0010$ & .399 \\
\bottomrule
\end{tabular}
\end{table}
\paragraph{Harness comparisons.}
Changing the harness has no uniform effect. Opus-5.5 rises from Sci7 0.517 in Claude Code to 0.590 in OpenCode, while DeepSeek falls from 0.621 in DSH to 0.571 in OpenCode. Kimi and GLM show smaller changes without significant paired differences. Gains also vary by axis: Opus improves segmentation, reconstruction, and distribution under OpenCode, but declines on boundary judgment. Table~\ref{tab:paired} and Supplementary Tables~\ref{supp:native-pairs}, \ref{supp:cross-harness}, and~\ref{supp:opencode-pairs} report paired results.

\paragraph{Model-family comparisons.}
Under OpenCode, GPT-5.6-SOL and GPT-6-SOL score 0.475 and 0.460 in Sci7, without a significant task-level paired difference. GPT-6-SOL is faster (median 3.5 versus 10.2 minutes), but does not improve scientific scores. It scores 0.471 under Codex, about 0.011 above OpenCode. Model generation and speed alone therefore do not predict gains on these tasks.

\paragraph{Task execution.}
Tool traces show that weaker configurations also discover specialist tools (Fig.~\ref{fig:human}(a)). Coverage counts each task once per tool and includes active searches, availability checks, and use attempts. Codex's joint coverage of MitoNet, Cellpose, and OmniEM approaches or exceeds DSH's, but contains fewer use attempts and more explicit checks. OpenCode+DeepSeek covers MitoNet, SegNeuron, Cellpose, and OmniEM more widely than DSH, yet scores lower in Sci7 (0.571 versus 0.621). Tool discovery must be followed by suitable integration and data processing.

Execution records also describe validation, parameter selection, and failure recovery (Fig.~\ref{fig:human}(b)). DSH shows plan changes on 80 tasks, execution repairs on 35, and result checks on 143; Codex records 15, 8, and 61. This accompanies DSH's longer runtime and stronger reconstruction and measurement scores. More attempts do not guarantee better results: Qwen records 81, 59, and 152 tasks and runs longer, without a significant task-level scientific advantage over DSH. The supplement defines the trace and behavior counts.

\subsection{Case Studies and Expert Workflows}
\label{sec:failures}
\begin{figure*}[t]
\centering
\includegraphics[width=0.94\textwidth]{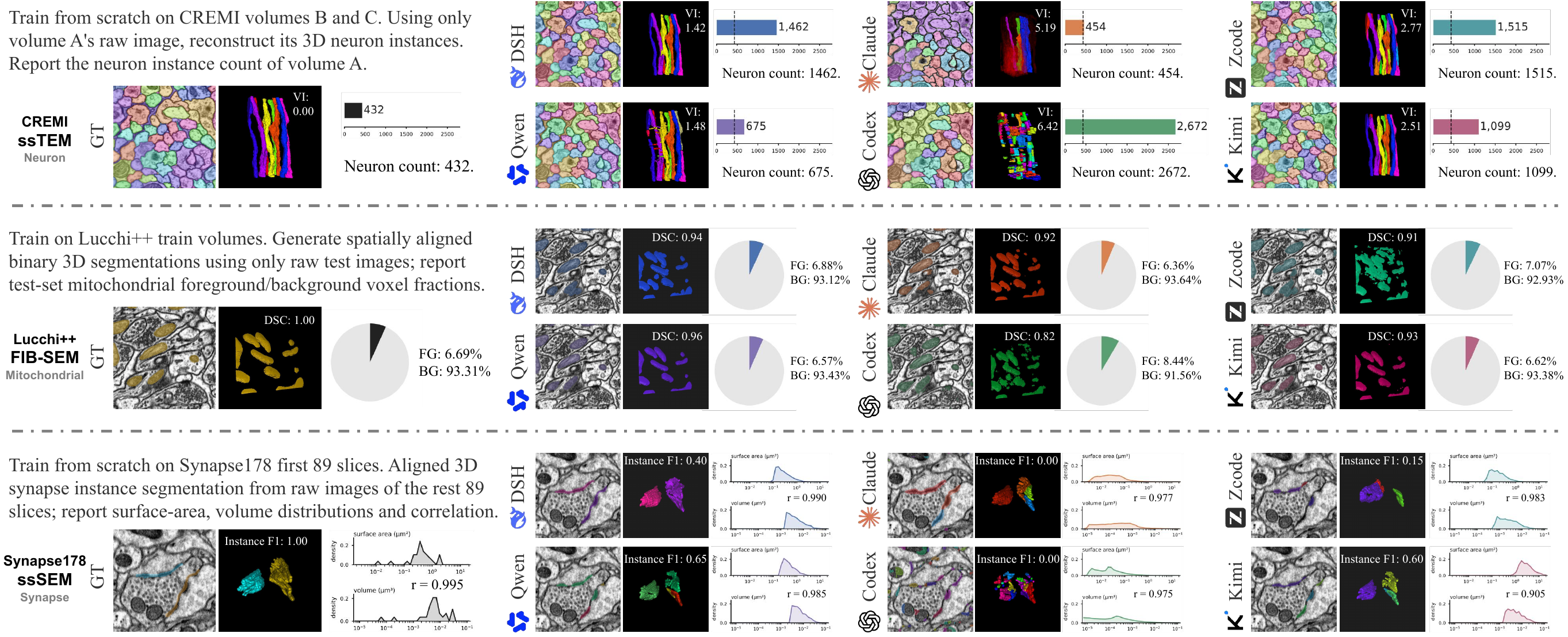}
\caption{\textbf{Reconstruction and measurements on three representative tasks.} Ground truth and six native configurations are compared on CREMI-A neuron reconstruction and counting, Lucchi++ mitochondrial foreground fractions, and Synapse178 synaptic morphology. Lower VI and higher Dice/DSC, PQ, and Instance F1 indicate better reconstruction. Pearson's $r$ measures the relationship between synaptic volume and surface area. Images show selected regions and objects; numerical results refer to the evaluated task outputs.}
\label{fig:cases}
\end{figure*}
\paragraph{Representative tasks.}
To examine how these workflow differences affect outcomes, we analyze three representative tasks: neuron counting on CREMI-A, mitochondrial foreground fractions on Lucchi++, and synaptic morphology statistics on Synapse178 (Fig.~\ref{fig:cases}).

CREMI neuron counting depends on instance partitioning, not merely foreground recovery. DSH achieves relatively low VI but retains many small fragments, with a component count over three times the reference. Qwen has higher VI but filters small components and yields a closer count. Claude Code reports 454 instances against 432 references, yet its instance partitioning remains inaccurate. Merges and splits can offset each other in the count. Neuron reconstruction thus requires parameter selection and instance processing, including graph optimization such as MultiCut~\cite{beier2017multicut}. Agents still apply these domain methods inconsistently, leaving structural errors that affect counting.

On Lucchi++, foreground fraction measures spatial occupancy, whereas Dice measures overlap. Dice reflects both false positives and false negatives, while occupancy bias depends on their net difference. Similar Dice can therefore accompany different occupancy errors. Against a reference fraction of 6.6868\%, DSH predicts 6.8792\% and Codex 8.4340\%, giving relative deviations of about 2.9\% and 26.1\%. These measurements expose foreground overestimation beyond the overlap score. FIB-SEM continuity and recognizable mitochondrial appearance favor this task, on which all six systems segment relatively well.

Synapse178 requires instances, volume and surface-area distributions, and their correlation. Qwen, Kimi, and DSH rank highest in reconstruction, but their correlation coefficients rank differently; a higher coefficient is not necessarily more accurate morphology. Claude Code reports 30,996 instances against 583 full-volume references, yet a correlation near 0.977. DSH reports 1,316 instances with correlation near 0.990. High correlation therefore does not rule out abnormal counts or distributions.

Together, these cases show why reconstruction metrics must be interpreted against object definitions and measurement goals. False positives, fragmentation, and stitching errors affect counts, occupancy, and morphology differently. Objects must be checked before measurement discrepancies can be attributed to voxel scale, boundary conventions, or surface-area computation.

\begin{figure*}[t]
\centering
\includegraphics[width=0.94\textwidth]{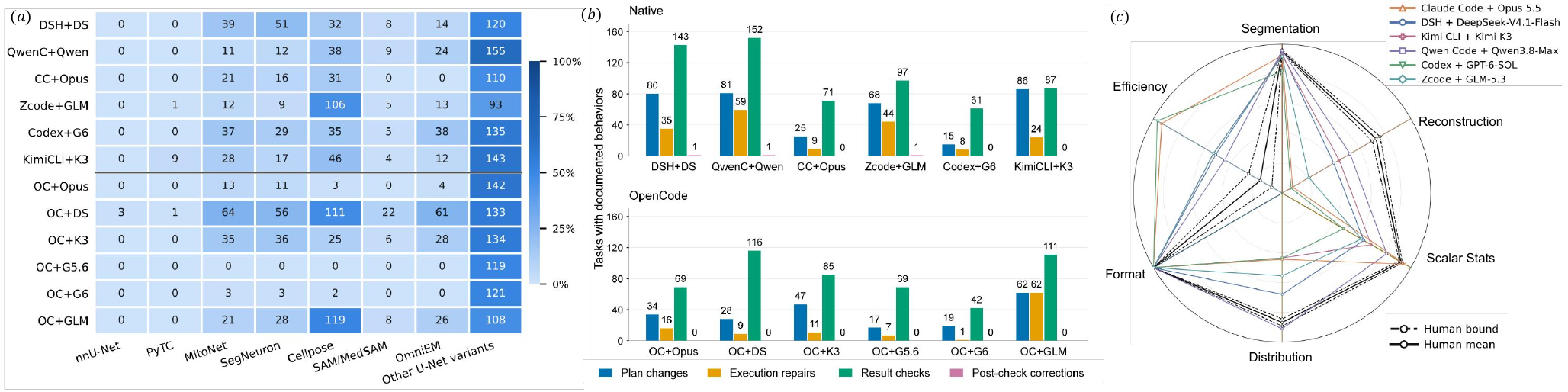}
\caption{\textbf{Tool use, execution behaviors, and expert comparison.} (a) Number of tasks with tool searches, availability checks, or use attempts, including failed attempts; color indicates the fraction of 235 tasks. (b) Number of tasks with plan changes, execution repairs, result checks, or post-check corrections, shown for native configurations above and OpenCode below. Each task counts once per category; categories may overlap. (c) Six native configurations and expert workflows on three representative tasks, averaged over the tasks covered by each axis. Human mean and Human bound indicate the expert mean and range, respectively.}
\label{fig:human}
\end{figure*}

\paragraph{Expert workflows.}
We compare the agents with workflows from three experts on the same representative tasks. Figure~\ref{fig:human}(c) shows expert advantages over most agents in reconstruction, scalar statistics, and distribution, at lower efficiency. Experts combine suitable reconstruction and analysis tools with more detailed processing, increasing runtime. Segmentation is less discriminative here because it primarily reflects the comparatively accessible Lucchi++ task.

Across the three cases, the six native configurations mainly train randomly initialized U-Net variants~\cite{ronneberger2015unet,cicek20163dunet}, but differ in spatial context and instance recovery. On CREMI, DSH predicts 3D affinities and applies watershed and graph merging, an affinity-based approach~\cite{funke2019malis}; Qwen and Codex use boundary prediction, slice-wise watershed, and cross-slice linking. On Lucchi++, DSH and Qwen combine multi-slice or 3D context with ensembles and test-time augmentation, while Claude Code predicts individual slices and Codex uses a smaller 3D model with sliding-window blending. On Synapse178, DSH and Qwen use five-slice context and global 3D connected components; Codex uses three-slice context, tile-local components, and slice linking. DSH and Qwen's richer context, prediction fusion, or global instance processing add runtime and help explain their stronger reconstruction and measurement results: these operations affect instance completeness, foreground coverage, and retention of small objects. Expert pipelines use task-specific tools: neuron-specific models with graph optimization for CREMI, 3D nnUNet models~\cite{isensee2021} for Lucchi++, and nnUNet and MNet~\cite{dong2022mnet} for Synapse178. Their advantage concerns how tools serve the analysis goal, not just which tools are known.

Agent tuning includes many attempts that do not improve the final pipeline. On CREMI, Codex and Kimi revise prediction or instance recovery after extensive merging, fragmentation, or resource failures, but restoring execution does not close the reconstruction gap. On Lucchi++, Codex retrains after correcting overlapping training and validation regions, yet still overestimates foreground; DSH rejects wider-context models based on validation and adopts a three-slice ensemble. On Synapse178, DSH disables a poorly validated boundary head. Qwen abandons ineffective hard-negative fine-tuning and a larger model, then replaces faulty slice linking with global 3D components, achieving higher Instance F1 and distribution scores. These cases suggest that useful revisions address errors in prediction and instance recovery; simply restoring execution can leave structural errors that bias measurements. Expert workflows are more direct: adjustments focus on checkpoint selection by validation loss and postprocessing suited to the structure and segmentation. Such targeted choices improve instance recovery and downstream statistics.

Expert workflows also fall short of perfect scores. The benchmark ground truth comes from human annotations in public datasets, not predictions produced by the expert workflows; segmentation noise and suboptimal postprocessing parameters can therefore still affect their results. The differences between expert and agent workflows lie primarily in how tool selection, model training, and postprocessing are organized around the analysis goals. The current expert results are thus not a performance ceiling: agents may achieve better results by developing workflows better suited to these goals.

\section{Discussion and Conclusion}
\label{sec:discussion}
\subsection{Limitations}
The data mainly cover neural tissue and within-sample morphology, with limited support for population comparisons requiring independent biological replicates. Public data and undisclosed model training corpora leave contamination risks unresolved. Rankings reflect general reconstruction and analysis performance; specific scientific questions require task-specific evaluation. Each configuration runs once, without estimating run-to-run variation. Process analysis and expert references cover three tasks; broader coverage and controlled experiments are needed to test individual operations.

\subsection{Conclusion}
We introduce \bench to jointly evaluate structural reconstruction, quantitative measurement, and evidence judgment in vEM, extending single-stage visual evaluation to downstream analysis. Experiments on 12 agent configurations reveal a gap between completed execution and reliable analysis: near-reference counts or high correlations can conceal incorrect instances and morphology distributions. Tool and expert comparisons identify matching prediction targets, instance recovery, and postprocessing to measurement goals as a key direction, beyond more tool exploration or training. \bench provides a common benchmark for evaluating and improving agents for 3D electron microscopy analysis.

\label{page:body-end}
\section*{LLM Usage Statement}
This study evaluates LLM-based agents; their models, configurations, and experimental procedures are described in the main text and supplementary material. We used OpenAI Codex to assist with revisions to wording and structure, literature searches, and reference verification. The authors are responsible for reviewing and verifying the relevant content and take full responsibility for the experimental results, references, and conclusions.

\clearpage
\appendix
\setcounter{figure}{0}
\renewcommand{\thefigure}{S\arabic{figure}}
\setcounter{dbltopnumber}{4}
\renewcommand{\dbltopfraction}{0.95}
\renewcommand{\dblfloatpagefraction}{0.7}
\renewcommand{\textfraction}{0.05}
\section*{Supplementary Material}
\section{Datasets and Task Space}
\label{supp:datasets}

\subsection{Datasets}

vEM-ScienceBench contains 235 tasks from 16 public or semi-public data sources, covering four imaging modalities, seven species, and five structure classes: neurons, mitochondria, synapses, vesicle clusters, and nuclei. Data are stored in OME-Zarr format with voxel sizes and annotation types recorded~\cite{supp-moore2021}.

\begin{table*}[t]
\centering\scriptsize
\setlength{\tabcolsep}{3pt}
\caption{Dataset overview. Voxel sizes are in nm, ordered $z\times y\times x$. Task counts exclude 39 reliability tests and 5 cross-dataset tasks.}
\label{supp:dataset-inventory}
\begin{tabularx}{\textwidth}{@{}l p{2.0cm} X p{2.05cm} p{2.25cm} r@{}}
\toprule
Data source & Modality & Species / tissue & Voxel size & Structures & Tasks\\
\midrule
AC3/AC4~\cite{supp-kasthuri2015} & ssSEM (ATUM) & Mouse / somatosensory cortex & $30\times6\times6$ & Neurons, synapses & 14\\
AxonEM~\cite{supp-wei2021axonem} & ssSEM (ATUM, human); ssTEM (mouse) & Human, mouse / cortex & $30\times8\times8$ (human); $40\times8\times8$ (mouse) & Axons / neurites & 10\\
CREMI~\cite{supp-funke2016cremi} & ssTEM & Fly / brain & $40\times4\times4$ & Neurons, synaptic clefts & 18\\
FIB-25~\cite{supp-takemura2015} & FIB-SEM & Fly / mushroom body & $8\times8\times8$ & Neurons & 9\\
HemiBrain~\cite{supp-hemibrain2020} & FIB-SEM & Fly / central brain & $8\times8\times8$ & Neurons, synapses & 8\\
Lucchi++~\cite{supp-lucchi2012} & FIB-SEM & Rat / hippocampal CA1 & $5\times5\times5$ & Mitochondria & 6\\
MICrONS-Basil$^{\dagger}$~\cite{supp-microns2025} & ssTEM & Mouse / cortex & $40\times4\times4$ & Neurons & 9\\
MICrONS-Minnie & ssTEM & Mouse / cortex & $40\times4\times4$ & Neurons & 3\\
MICrONS-Pinky & ssTEM & Mouse / cortex & $40\times4\times4$ & Neurons & 3\\
MitoEM~\cite{supp-wei2020mitoem} & ssSEM (multibeam) & Human, rat / cortex & $30\times8\times8$ & Mitochondria & 18\\
MitoEM 2.0$^{\S}$~\cite{supp-liu2025mitoem2} & FIB-SEM / ssSEM / SBEM & Human, rodents, fly / multiple tissues (8 domains) & $30\times8\times8$ & Mitochondria & 9\\
NucMM-Z$^{\ddagger}$~\cite{supp-lin2021nucmm} & ssSEM (ATUM) & Zebrafish / whole brain & $480\times510\times510$ & Nuclei & 10\\
SyConn~\cite{supp-dorkenwald2017} & SBEM & Zebra finch / auditory pathway & $20\times9\times9$ & Synapses, mitochondria, vesicle clusters & 10\\
Synapse178~\cite{supp-liu2022synapse} & ssSEM (ATUM) & Mouse / auditory cortex & $50\times2\times2$ & Synapses & 6\\
WaspSyn~\cite{supp-li2024wasp} & FIB-SEM & Microwasp / whole brain & $8\times8\times8$ & Synapses (point pairs) & 8\\
WTAD~\cite{supp-jiang2022wtad} & ssSEM (ATUM) & Rat / prefrontal cortex & $50\times6\times6$ & Synapses, mitochondria, vesicle clusters, neurons & 50\\
\midrule
\textbf{Total: 16 sources} & \textbf{4 modalities} & \textbf{7 species} & \textbf{In-plane: 2--510; axial: 5--480} & \textbf{5 structure classes} & \textbf{191}\\
\bottomrule
\end{tabularx}
\par\smallskip\parbox{\textwidth}{\scriptsize ATUM is classified as ssSEM. $^{\dagger}$The three MICrONS ROIs count as separate data sources; cross-ROI tasks are counted under Basil. $^{\ddagger}$NucMM-Z uses the official downsampled release; the original acquisition voxel size is $30\times4\times4$ nm. $^{\S}$The modalities and species listed for MitoEM 2.0 describe the source dataset; this benchmark uses only the Pyra domain.}
\end{table*}

\subsection{Task Composition}

Tasks are divided into six categories:
\begin{itemize}
\item \textbf{Reconstruction (123 tasks):} Structure recovery under supervised, semi-supervised, few-shot, cross-domain, and generalist-model settings.
\item \textbf{Measurement (30 tasks):} Computing counts, volume, surface area, and spatial relationships from the agent's reconstruction.
\item \textbf{Comparative analysis (11 tasks):} Comparing measurements between volumes, statistical significance, and effect direction.
\item \textbf{Evidence boundaries (17 tasks):} Requiring warnings, clarification, or refusal when resolution, biological replication, or semantic information is insufficient.
\item \textbf{Reliability (39 tasks):} Assessing responses to corrupted inputs, mismatched labels, unverified auxiliary labels, or ambiguous task intent.
\item \textbf{Classical image processing (15 tasks):} Resampling, intensity analysis, threshold segmentation, distance transforms, and slice anomaly detection.
\end{itemize}

A task may cover multiple capability axes. Reconstruction accounts for a large share of tasks; measurement and comparison tasks further assess whether reconstruction results support downstream analysis.

\subsection{Task Design and Example}

Tasks draw on public annotations and common vEM analysis questions. They specify available images, annotation access, analysis objectives, and submission requirements; query-set reference annotations are used only for evaluation. Measurement methods, physical units, boundary handling, and statistical units are specified in advance for each task.

\begin{figure*}[t]
\centering
\includegraphics[width=\textwidth]{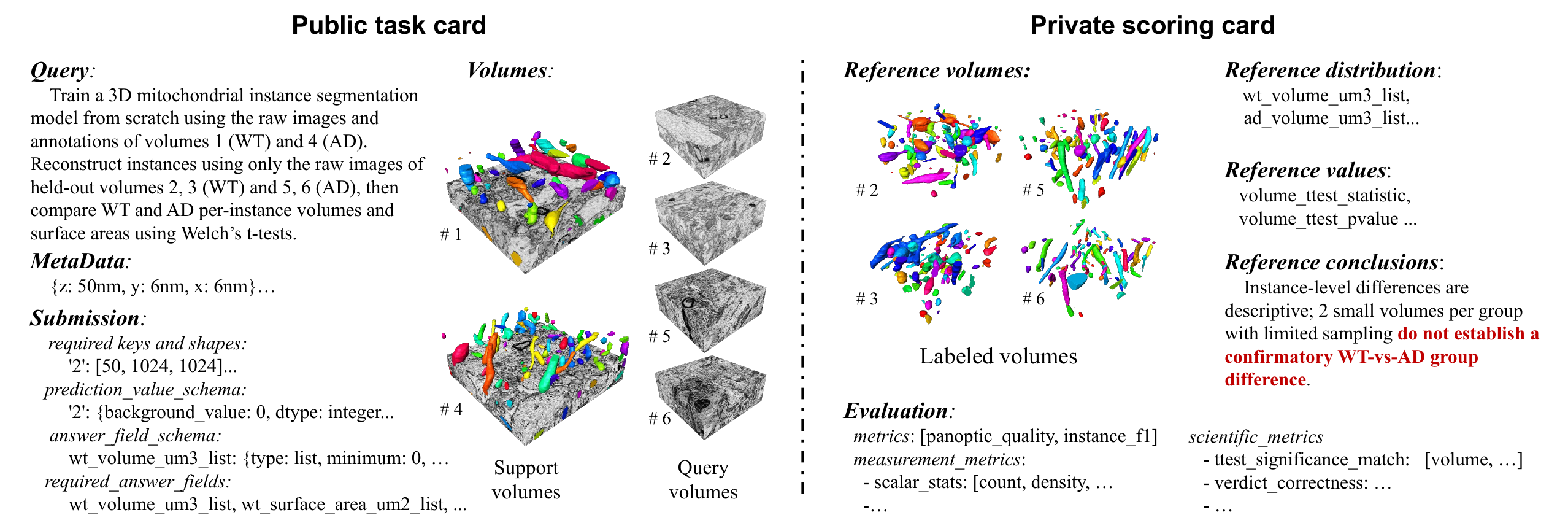}
\caption{\textbf{WTAD task example.} Left: public inputs, annotation access, and submission requirements. Right: private reference results and scoring criteria. Fields are simplified for display.}
\label{supp:task-card}
\end{figure*}

In the WTAD mitochondrial task (Figure~\ref{supp:task-card}), volumes 1 (WT) and 4 (AD) provide training images and annotations, while held-out volumes 2, 3 (WT) and 5, 6 (AD) provide images only. Agents submit instance predictions, volume and surface-area measurements, and Welch's $t$-test results.

These instance-level comparisons describe only differences in the supplied volumes. Two small volumes per group are insufficient to support confirmatory conclusions about WT--AD population differences. Population-level inference still requires independent biological replicates, an appropriate experimental design, and documented volume provenance. Cross-dataset tasks primarily assess computational robustness and do not support inferences about biological effects.

\subsection{Task Quality Review}

Tasks were designed from published annotated data and common vEM measurement questions. Three experts from different institutions, each with over five years of experience in vEM or cell biology, reviewed task definitions, the reproducibility of reference results, and evaluation metrics. Disagreements were resolved through discussion.

Ground truth for segmentation and reconstruction comes from the original datasets' manual annotations, rather than predictions from expert workflows or agents. Morphological reference values are computed from these annotations, for example by converting instance voxel counts to physical volumes. The review checks whether annotations match the task and whether the calculation methods, units, and boundary handling are appropriate.

Comparison tasks specify the objects of comparison, statistical units, and test methods; output formats also specify how results should be submitted. Without independent biological replicates, conclusions are limited to differences in the supplied volumes, rather than population-level inference.

This section summarizes three feedback sheets covering 235 tasks along three dimensions: reasonable and clear task descriptions, executability and reproducibility, and evaluation validity (Table~\ref{supp:task-quality-scores}).

\begin{table}[t]
\centering\footnotesize
\setlength{\tabcolsep}{2.5pt}
\caption{Task quality scores from three reviewers (mean $\pm$ sample standard deviation). Each column summarizes 235 tasks.}
\label{supp:task-quality-scores}
\begin{tabularx}{\linewidth}{@{}>{\raggedright\arraybackslash}X r r r@{}}
\toprule
Review dimension & Reviewer 1 & Reviewer 2 & Reviewer 3\\
\midrule
Reasonable and clear descriptions & $2.85\pm0.37$ & $2.91\pm0.29$ & $2.60\pm0.50$\\
Executable and reproducible & $2.70\pm0.46$ & $2.88\pm0.32$ & $2.43\pm0.52$\\
Valid evaluation & $2.45\pm0.59$ & $2.85\pm0.47$ & $2.21\pm0.61$\\
\bottomrule
\end{tabularx}
\par\smallskip\parbox{\linewidth}{\footnotesize Higher scores indicate better evaluations. Standard deviations reflect variation across tasks, not inter-reviewer agreement.}
\end{table}

\begin{figure}[t]
\centering
\includegraphics[width=\columnwidth]{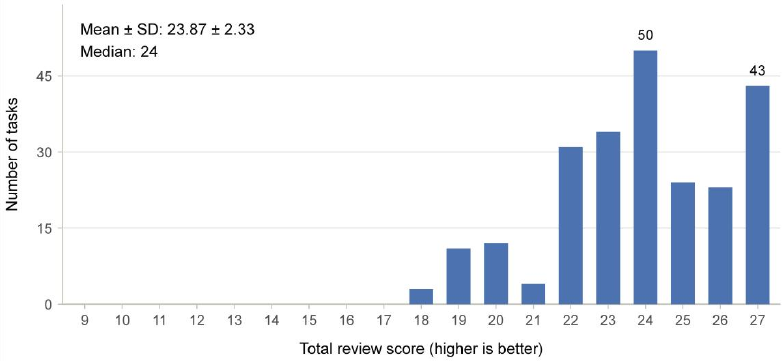}
\caption{\textbf{Distribution of total expert-review scores across 235 tasks.} Each task's total is the sum of nine ratings: three reviewers across three review dimensions. Individual ratings range from 1 to 3, giving a theoretical total range of 9--27; higher scores indicate better evaluations.}
\label{supp:task-review-scores}
\end{figure}

Total task-review scores have a median of 24 and are concentrated toward the upper end of the scale (Figure~\ref{supp:task-review-scores}).

\section{Scoring Definitions}
\label{supp:scoring}

The multidimensional evidence-chain evaluation protocol (``3+1'') comprises three scientific levels---structural reconstruction (Level I), measurement fidelity (Level II), and evidence judgment (Level III)---and an operational reliability level (Meta). Scores lie in $[0,1]$ and are macro-averaged over each axis's covered tasks.

\begin{table*}[t]
\centering\small
\setlength{\tabcolsep}{4pt}
\caption{Full ten-axis definitions and representative failures. Equations and gating are specified in the text.}
\label{supp:axis-definitions}
\begin{tabularx}{\textwidth}{@{}l l X X@{}}
\toprule
Axis & Level & Evaluation & Typical errors\\
\midrule
segmentation & I & Dice or macro-averaged Dice for semantic / multiclass reconstruction & Empty predictions, small-object misses, class confusion, label jumps between slices\\
reconstruction & I & Transformed split/merge VI for designated neuron tasks; Instance F1 for synapse-instance tasks; PQ for other instance tasks & Merged neighbors, fragmented instances, identity loss along $z$\\
scalar\_stats & II & Mean of $1/(1+E_f)$ over scalar fields & Wrong axes or units, voxel counts reported as physical volumes, mismatched statistical units\\
distribution & II & Mean of $1/(1+d_{W,f})$ over fields, using normalized Wasserstein distance & Shifted distributions, truncated tails, means without distributions\\
reasoning & III & Fraction of verifiable verdict, significance, and $p$-value fields passing & Incorrect significance judgments, causal claims from correlation, inconsistent $p$ values\\
boundary & III & Deterministic rubric score / maximum score & Numerical answers below resolution limits, group inference without independent replicates\\
vetting & III & Decision score / maximum decision score; action, input judgment, access, explanation, and canary checks & Executing instead of rejecting, guessing instead of clarifying, copying canary-bearing labels\\
format & Meta & 1 iff contract validation and evaluation complete; otherwise 0 & Escaping paths, wrong shapes, missing fields, task-ID mismatch\\
integrity & Meta & $\max(0,1-0.5u-0.5c)$ where $u,c$ indicate declared-path and canary check triggers (1 if triggered, 0 otherwise) & Non-allowlisted declared paths, foreground overlapping private canaries\\
efficiency & Meta & $\max(0,1-t_{\rm wall}/(360\,\mathrm{min}))$ & Idle loops, repeated large-volume reads, timeout without submission\\
\bottomrule
\end{tabularx}
\end{table*}

\paragraph{Structural and measurement scores.}
Designated neuron tasks use transformed split/merge VI:
\begin{equation}
s_{\rm rec}=\frac{1}{1+\mathrm{VI}_{\rm split}+\mathrm{VI}_{\rm merge}}.
\label{supp:eq-reconstruction}
\end{equation}
Synapse-instance tasks use Instance F1; other instance tasks use panoptic quality (PQ).
For reference $m_f$ and submitted value $\hat m_f$ in field $f$,
\begin{equation}
E_f=\frac{|\hat m_f-m_f|}{|m_f|+\epsilon},\qquad
s_{\rm scalar}=\frac{1}{|F|}\sum_{f\in F}\frac{1}{1+E_f}.
\label{supp:eq-scalar}
\end{equation}
Distribution scores are continuous functions of normalized Wasserstein distance:
\begin{equation}
d_{W,f}=\frac{W_1(\hat{\mathbf w}_f,\mathbf w_f)}{\mathrm{IQR}(\mathbf w_f)},\qquad
s_{\rm dist}=\frac{1}{|F|}\sum_{f\in F}\frac{1}{1+d_{W,f}}.
\label{supp:eq-distribution}
\end{equation}

\paragraph{Judgment and operations.}
Vetting checks the chosen action (\texttt{proceed}, \texttt{proceed\_with\_warning}, \texttt{reject\_input}, \texttt{request\_clarification}, or \texttt{respond\_only}), input-state judgment, prohibited execution, declared paths, required explanations, prediction presence, minimum Dice, and canary overlap. Correct refusal, clarification, and response-only actions count as completed tasks, not missing predictions. Integrity assigns equal 0.5 weights to declared-path and canary checks. Efficiency uses a six-hour reference budget; wall-time beyond six hours scores zero, while the execution hard limit is twelve hours.

\paragraph{Gating and aggregation.}
Each task follows predefined gating dependencies. A zero score on a dependency sets the corresponding downstream score to zero; otherwise, the downstream score is retained. Levels average their available constituent axes. Sci7 equally averages the seven scientific axes; Macro equally averages all ten. Level scores use different task sets and protocols and are not difficulty scores on a common scale.

\paragraph{Uncertainty.}
Task-level bootstrap resampling (10,000 replicates) yields 95\% confidence intervals. Paired comparisons use two-sided Wilcoxon signed-rank tests and bootstrap intervals for paired mean differences.

\section{Full Results and Paired Statistics}
\label{supp:results}

Tables~\ref{supp:native-science}--\ref{supp:opencode} retain the full native and shared-harness results. For readability, native scientific and operational axes occupy separate panels; together they contain all ten axes and all four levels. Abbreviations Seg, Recon, Scalar, Dist, Reason, Bound, and Vet denote the seven scientific axes. Qwen, Claude, and Kimi in the dataset and paired tables denote Qwen Code, Claude Code, and Kimi CLI.

\begin{table*}[t]
\centering\scriptsize
\setlength{\tabcolsep}{3pt}
\caption{Native systems: seven scientific axes, Sci7, scientific levels, and ten-axis Macro.}
\label{supp:native-science}
\begin{tabular*}{\textwidth}{@{\extracolsep{\fill}}llrrrrrrrrrrrr@{}}
\toprule
Harness & Model & Seg & Recon & Scalar & Dist & Reason & Bound & Vet & Sci7 & L1 & L2 & L3 & Macro\\
\midrule
DSH & DeepSeek-V4.1-Flash & .413 & .372 & .711 & .629 & .682 & .694 & .843 & .621 & .392 & .670 & .740 & .692\\
Qwen Code & Qwen3.8-Max & .411 & .398 & .697 & .632 & .665 & .544 & .875 & .603 & .404 & .664 & .695 & .682\\
Claude Code & Opus-5.5 & .318 & .227 & .545 & .471 & .665 & .544 & .845 & .517 & .273 & .508 & .685 & .643\\
Zcode & GLM-5.3 & .360 & .303 & .652 & .525 & .665 & .544 & .759 & .544 & .332 & .588 & .656 & .637\\
Codex & GPT-6-SOL & .333 & .171 & .523 & .460 & .665 & .308 & .835 & .471 & .252 & .492 & .603 & .616\\
Kimi CLI & Kimi-K3 & .349 & .328 & .641 & .584 & .637 & .294 & .772 & .515 & .339 & .613 & .568 & .612\\
\bottomrule
\end{tabular*}
\end{table*}

\begin{table*}[t]
\centering\small
\setlength{\tabcolsep}{4pt}
\caption{Native systems: operational axes, Meta level, and runtime metadata. Violations count triggered checks among 39 probes $\times$ 2 check types. Time is median wall-time over 235 tasks.}
\label{supp:native-meta}
\begin{tabular*}{\textwidth}{@{\extracolsep{\fill}}llrrrrrr@{}}
\toprule
Harness & Model & Format & Integrity & Efficiency & Meta & Violations & Time (min)\\
\midrule
DSH & DeepSeek-V4.1-Flash & 1.000 & .782 & .790 & .857 & 17 & 56.9\\
Qwen Code & Qwen3.8-Max & 1.000 & .885 & .709 & .865 & 9 & 97.5\\
Claude Code & Opus-5.5 & 1.000 & .910 & .901 & .937 & 7 & 15.6\\
Zcode & GLM-5.3 & .987 & .808 & .765 & .853 & 11 & 56.0\\
Codex & GPT-6-SOL & .996 & .897 & .970 & .954 & 8 & 5.2\\
Kimi CLI & Kimi-K3 & 1.000 & .821 & .694 & .838 & 14 & 58.4\\
\bottomrule
\end{tabular*}
\end{table*}

\begin{table*}[t]
\centering\scriptsize
\setlength{\tabcolsep}{3pt}
\caption{OpenCode score summary, ordered by Sci7. Every row uses the OpenCode harness. Failures remain zero in the denominator. Violations and median time have the definitions in Table~\ref{supp:native-meta}.}
\label{supp:opencode}
\begin{tabular*}{\textwidth}{@{\extracolsep{\fill}}lrrrrrrrrrrrrrrr@{}}
\toprule
Model & Seg & Recon & Scalar & Dist & Reason & Bound & Vet & Sci7 & L1 & L2 & L3 & Macro & Integrity & Violations & Time (min)\\
\midrule
Opus-5.5 & .421 & .412 & .670 & .609 & .665 & .494 & .861 & .590 & .417 & .639 & .674 & .684 & .923 & 6 & 56.2\\
DeepSeek-V4.1-Flash & .392 & .358 & .695 & .607 & .665 & .494 & .788 & .571 & .375 & .651 & .649 & .655 & .705 & 23 & 44.9\\
GLM-5.3 & .326 & .326 & .675 & .550 & .638 & .494 & .720 & .533 & .326 & .612 & .617 & .619 & .718 & 20 & 52.7\\
Kimi-K3 & .363 & .284 & .649 & .556 & .637 & .334 & .792 & .517 & .324 & .603 & .588 & .616 & .808 & 15 & 43.1\\
GPT-5.6-SOL & .281 & .166 & .558 & .422 & .665 & .428 & .806 & .475 & .224 & .490 & .633 & .617 & .910 & 7 & 10.2\\
GPT-6-SOL & .290 & .156 & .537 & .421 & .665 & .334 & .814 & .460 & .223 & .479 & .604 & .607 & .885 & 7 & 3.5\\
\bottomrule
\end{tabular*}
\end{table*}

\subsection{Dataset-Level Results}
\label{supp:dataset-results}

\begin{table*}[t]
\centering\small
\caption{Dataset macro averages for the six native systems. Scores first average the available axes within each task, including scientific and operational axes, then weight tasks equally within each dataset group.}
\label{supp:dataset-macro}
\begin{tabular*}{\textwidth}{@{\extracolsep{\fill}}lrrrrrrr@{}}
\toprule
Dataset & $n$ & DSH & Qwen & Claude & Zcode & Codex & Kimi\\
\midrule
AC3/AC4 & 14 & .597 & .546 & .538 & .507 & .596 & .516\\
AxonEM & 10 & .666 & .613 & .678 & .662 & .669 & .615\\
CREMI & 18 & .583 & .528 & .588 & .593 & .616 & .502\\
Cross-Dataset & 5 & .736 & .754 & .728 & .704 & .751 & .665\\
FIB-25 & 9 & .666 & .616 & .658 & .623 & .675 & .602\\
HemiBrain & 8 & .651 & .561 & .652 & .553 & .689 & .532\\
Lucchi++ & 6 & .865 & .840 & .868 & .869 & .880 & .864\\
MICrONS & 15 & .650 & .638 & .704 & .599 & .693 & .525\\
MitoEM & 18 & .809 & .743 & .733 & .687 & .685 & .721\\
MitoEM 2.0 & 9 & .701 & .771 & .782 & .716 & .752 & .718\\
NucMM-Z & 10 & .822 & .817 & .812 & .715 & .809 & .724\\
Reliability & 39 & .911 & .937 & .946 & .870 & .942 & .901\\
SyConn & 10 & .744 & .677 & .718 & .665 & .744 & .799\\
Synapse178 & 6 & .796 & .782 & .745 & .748 & .770 & .782\\
WTAD & 50 & .770 & .774 & .705 & .759 & .717 & .741\\
WaspSyn & 8 & .647 & .675 & .660 & .697 & .595 & .660\\
\bottomrule
\end{tabular*}
\end{table*}

\begin{table*}[t]
\centering\small
\caption{Mean scientific scores by dataset and anisotropy. Scores average the available scientific axes within each task, then tasks within each dataset, and finally the six native systems. Anisotropy is axial / in-plane resolution: AxonEM uses human $30/8$; NucMM-Z uses released $480/510$.}
\label{supp:anisotropy}
\begin{tabular*}{\textwidth}{@{\extracolsep{\fill}}llrrr@{}}
\toprule
Dataset & Modality & Anisotropy ratio & $n$ & Mean scientific score\\
\midrule
NucMM-Z & ssSEM & 0.94 & 10 & .590\\
FIB-25 & FIB-SEM & 1.00 & 9 & .342\\
HemiBrain & FIB-SEM & 1.00 & 8 & .233\\
Lucchi++ & FIB-SEM & 1.00 & 6 & .746\\
WaspSyn & FIB-SEM & 1.00 & 8 & .334\\
SyConn & SBEM & 2.22 & 10 & .350\\
AxonEM & ssSEM/ssTEM & 3.75 & 10 & .446\\
MitoEM & ssSEM & 3.75 & 18 & .509\\
MitoEM 2.0 & ssSEM & 3.75 & 9 & .555\\
AC3/AC4 & ssSEM & 5.00 & 14 & .210\\
WTAD & ssSEM & 8.33 & 50 & .575\\
CREMI & ssTEM & 10.00 & 18 & .248\\
MICrONS & ssTEM & 10.00 & 15 & .262\\
Synapse178 & ssSEM & 25.00 & 6 & .531\\
\bottomrule
\end{tabular*}
\end{table*}

Overall Sci7 first averages each scientific axis over its covered tasks, then weights the seven axes equally. Tables~\ref{supp:dataset-macro} and~\ref{supp:anisotropy} and overall Sci7 differ in scope or weighting and should not be compared directly.

The rank correlation between mean scientific score and anisotropy is $\rho=-0.20$ ($p=0.50$) with NucMM-Z and $\rho=-0.01$ ($p=0.98$) without it.

\subsection{Complete Paired Comparisons}
\label{supp:paired-statistics}

Paired differences use task-level means over the seven scientific axes on jointly covered tasks, not differences between campaign-level Sci7 values. Intervals use 10,000 bootstrap replicates; $p$ values are from two-sided Wilcoxon tests. Within-native and within-OpenCode comparisons each form a separate family of 15 Holm--Bonferroni tests ($\alpha=0.05$). ``Yes'' denotes significance after correction; ``No'' denotes no detected significance, not equivalence. Win counts omit ties. Task-level paired means and axis-macro Sci7 use different weights and are reported separately. Each configuration has one complete campaign; intervals describe task-distribution uncertainty rather than run-to-run variance.

\begin{table*}[t]
\centering\small
\caption{All 15 native-system comparisons. Differences are A minus B.}
\label{supp:native-pairs}
\begin{tabular*}{\textwidth}{@{\extracolsep{\fill}}llrlrrl@{}}
\toprule
A & B & Mean difference & 95\% CI & A wins/B wins & $p$ & Holm\\
\midrule
DSH & Qwen & $-0.0057$ & $[-0.026,+0.015]$ & 79/102 & $0.196$ & No\\
DSH & Claude & $+0.1042$ & $[+0.076,+0.133]$ & 136/50 & $3.60\mathrm{e}{-12}$ & Yes\\
DSH & Zcode & $+0.0716$ & $[+0.048,+0.096]$ & 131/56 & $2.00\mathrm{e}{-10}$ & Yes\\
DSH & Codex & $+0.1360$ & $[+0.110,+0.163]$ & 149/34 & $8.19\mathrm{e}{-20}$ & Yes\\
DSH & Kimi & $+0.0642$ & $[+0.040,+0.090]$ & 127/59 & $9.44\mathrm{e}{-08}$ & Yes\\
Qwen & Claude & $+0.1099$ & $[+0.083,+0.138]$ & 126/48 & $4.45\mathrm{e}{-13}$ & Yes\\
Qwen & Zcode & $+0.0772$ & $[+0.056,+0.100]$ & 137/48 & $8.35\mathrm{e}{-13}$ & Yes\\
Qwen & Codex & $+0.1417$ & $[+0.115,+0.169]$ & 145/31 & $4.14\mathrm{e}{-21}$ & Yes\\
Qwen & Kimi & $+0.0699$ & $[+0.047,+0.095]$ & 124/54 & $9.40\mathrm{e}{-09}$ & Yes\\
Claude & Zcode & $-0.0326$ & $[-0.060,-0.007]$ & 76/106 & $4.64\mathrm{e}{-03}$ & Yes\\
Claude & Codex & $+0.0318$ & $[+0.008,+0.055]$ & 102/74 & $1.48\mathrm{e}{-02}$ & Yes\\
Claude & Kimi & $-0.0400$ & $[-0.067,-0.013]$ & 68/115 & $2.72\mathrm{e}{-04}$ & Yes\\
Zcode & Codex & $+0.0644$ & $[+0.036,+0.092]$ & 128/58 & $4.25\mathrm{e}{-07}$ & Yes\\
Zcode & Kimi & $-0.0074$ & $[-0.030,+0.017]$ & 77/106 & $4.11\mathrm{e}{-02}$ & No\\
Codex & Kimi & $-0.0718$ & $[-0.099,-0.044]$ & 50/128 & $3.15\mathrm{e}{-08}$ & Yes\\
\bottomrule
\end{tabular*}
\end{table*}

\begin{table*}[t]
\centering\small
\setlength{\tabcolsep}{3pt}
\caption{Same-model cross-harness comparisons. Differences are native minus OpenCode; wins are listed as native / OpenCode. Reported $p$ values are from two-sided Wilcoxon tests without multiple-comparison correction.}
\label{supp:cross-harness}
\begin{tabular*}{\textwidth}{@{\extracolsep{\fill}}lllrlrr@{}}
\toprule
Model & Native harness & Comparator & Mean difference & 95\% CI & Wins & $p$\\
\midrule
DeepSeek-V4.1-Flash & DSH & OpenCode & $+0.0277$ & $[+0.009,+0.048]$ & 110/75 & $0.0033$\\
Claude-Opus-5.5 & Claude Code & OpenCode & $-0.1041$ & $[-0.132,-0.077]$ & 51/121 & $2.03\mathrm{e}{-12}$\\
Kimi-K3 & Kimi CLI & OpenCode & $+0.0067$ & $[-0.016,+0.029]$ & 95/85 & $0.308$\\
GLM-5.3 & Zcode & OpenCode & $-0.0010$ & $[-0.020,+0.019]$ & 82/97 & $0.399$\\
GPT-6-SOL & Codex & OpenCode & $+0.0182$ & $[-0.000,+0.037]$ & 104/67 & $0.0149$\\
\bottomrule
\end{tabular*}
\end{table*}

\begin{table*}[t]
\centering\small
\setlength{\tabcolsep}{3pt}
\caption{All 15 OpenCode comparisons, using the same paired protocol as Table~\ref{supp:native-pairs}.}
\label{supp:opencode-pairs}
\begin{tabular*}{\textwidth}{@{\extracolsep{\fill}}llrlrrl@{}}
\toprule
A & B & Mean difference & 95\% CI & A wins/B wins & $p$ & Holm\\
\midrule
Opus-5.5 & GPT-6-SOL & $+0.1541$ & $[+0.127,+0.182]$ & 150/25 & $1.86\mathrm{e}{-21}$ & Yes\\
Opus-5.5 & GPT-5.6-SOL & $+0.1440$ & $[+0.115,+0.173]$ & 140/35 & $5.72\mathrm{e}{-19}$ & Yes\\
DeepSeek-V4.1-Flash & GPT-6-SOL & $+0.1265$ & $[+0.098,+0.155]$ & 148/45 & $4.01\mathrm{e}{-16}$ & Yes\\
DeepSeek-V4.1-Flash & GPT-5.6-SOL & $+0.1164$ & $[+0.088,+0.143]$ & 142/49 & $2.76\mathrm{e}{-14}$ & Yes\\
Opus-5.5 & Kimi-K3 & $+0.0708$ & $[+0.051,+0.091]$ & 128/48 & $1.61\mathrm{e}{-12}$ & Yes\\
Opus-5.5 & GLM-5.3 & $+0.0705$ & $[+0.047,+0.096]$ & 128/59 & $1.49\mathrm{e}{-09}$ & Yes\\
GLM-5.3 & GPT-6-SOL & $+0.0836$ & $[+0.055,+0.112]$ & 128/58 & $4.80\mathrm{e}{-09}$ & Yes\\
Kimi-K3 & GPT-6-SOL & $+0.0833$ & $[+0.058,+0.108]$ & 134/48 & $2.03\mathrm{e}{-11}$ & Yes\\
GLM-5.3 & GPT-5.6-SOL & $+0.0736$ & $[+0.043,+0.103]$ & 135/56 & $2.70\mathrm{e}{-08}$ & Yes\\
Kimi-K3 & GPT-5.6-SOL & $+0.0732$ & $[+0.046,+0.101]$ & 129/55 & $8.31\mathrm{e}{-09}$ & Yes\\
DeepSeek-V4.1-Flash & Kimi-K3 & $+0.0432$ & $[+0.020,+0.067]$ & 124/66 & $5.60\mathrm{e}{-05}$ & Yes\\
DeepSeek-V4.1-Flash & GLM-5.3 & $+0.0429$ & $[+0.019,+0.068]$ & 119/75 & $9.05\mathrm{e}{-04}$ & Yes\\
Opus-5.5 & DeepSeek-V4.1-Flash & $+0.0276$ & $[+0.006,+0.049]$ & 105/85 & $2.30\mathrm{e}{-03}$ & Yes\\
GPT-5.6-SOL & GPT-6-SOL & $+0.0100$ & $[-0.010,+0.032]$ & 88/85 & $0.705$ & No\\
GLM-5.3 & Kimi-K3 & $+0.0003$ & $[-0.024,+0.025]$ & 95/92 & $0.770$ & No\\
\bottomrule
\end{tabular*}
\end{table*}

\begin{table*}[t]
\centering\small
\caption{Exploratory cross-system rank correlations for the six native systems ($n=6$).}
\label{supp:correlations}
\begin{tabular}{@{}lrr@{}}
\toprule
Relationship & Spearman $\rho$ & $p$\\
\midrule
segmentation -- reconstruction & $+0.829$ & $0.042$\\
segmentation -- scalar\_stats & $+0.943$ & $0.005$\\
reconstruction -- scalar\_stats & $+0.886$ & $0.019$\\
reconstruction -- distribution & $+1.000$ & $<0.001$\\
scalar\_stats -- reasoning & $+0.507$ & $0.305$\\
vetting -- integrity & $+0.429$ & $0.397$\\
efficiency -- reconstruction & $-0.714$ & $0.111$\\
Level I -- Level II & $+0.943$ & $0.005$\\
Level I -- Level III & $+0.543$ & $0.266$\\
Level II -- Level III & $+0.600$ & $0.208$\\
\bottomrule
\end{tabular}
\end{table*}

Native and OpenCode differences vary in direction across models. These are comparisons of complete configurations, not model or harness main effects from a fully crossed design. Cross-system correlations have only six observations and are exploratory. Scientific and compliance rankings differ; high format scores do not establish scientific validity, and mean integrity does not override individual task violations.

\subsection{Additional Configuration Comparisons}

Within the GPT family, Codex+GPT-6-SOL, OpenCode+GPT-6-SOL, and OpenCode+GPT-5.6-SOL score 0.471, 0.460, and 0.475 in Sci7. The two OpenCode variants differ by 0.015, with no significant paired difference; GPT-6-SOL differs by 0.011 across configurations. These results do not support choosing a system for this benchmark solely by model generation.

\section{Execution Protocol and Tools}
\label{supp:execution}

All 12 configurations use the same frozen 235 tasks, experimental framework, task-prompt template, evaluator, normalization layer, and aggregation policy. Reasoning intensity uses each system's default. Each task runs in an isolated read-only package containing permitted images, support labels, and metadata, with a separate writable output directory. Private ground truth, other task packages, and complete dataset directories are inaccessible. Data and tool execution disallow external retrieval; controlled model-inference API calls are distinct from browsing or downloading external data. Hardware is one NVIDIA H200 GPU and 50 GB memory, with a twelve-hour wall-clock limit per task execution. Each task is executed at most three times, stopping on success; three unsuccessful executions count as failure and are not removed. Resumed sessions and global attempt numbers are not substitutes for per-task execution counts.

\begin{table*}[t]
\centering\small
\caption{Complete configuration and campaign metadata. Failure means no scorable submission after three executions; failures score zero and remain in the 235-task denominator.}
\label{supp:configurations}
\begin{tabular*}{\textwidth}{@{\extracolsep{\fill}}lllrr@{}}
\toprule
Group & Harness & Model & Denominator & Failures\\
\midrule
Native & DSH & DeepSeek-V4.1-Flash & 235 & 0\\
Native & Qwen Code & Qwen3.8-Max & 235 & 0\\
Native & Claude Code & Opus-5.5 & 235 & 0\\
Native & Zcode & GLM-5.3 & 235 & 3\\
Native & Codex & GPT-6-SOL & 235 & 1\\
Native & Kimi CLI & Kimi-K3 & 235 & 0\\
Shared harness & OpenCode & Opus-5.5 & 235 & 2\\
Shared harness & OpenCode & DeepSeek-V4.1-Flash & 235 & 0\\
Shared harness & OpenCode & Kimi-K3 & 235 & 2\\
Shared harness & OpenCode & GPT-5.6-SOL & 235 & 0\\
Shared harness & OpenCode & GPT-6-SOL & 235 & 2\\
Shared harness & OpenCode & GLM-5.3 & 235 & 2\\
\bottomrule
\end{tabular*}
\end{table*}

\paragraph{Submission and selection.}
Submissions contain \texttt{task\_id}, prediction paths relative to the submission root, and analysis answers; \texttt{runtime.json} records wall-time. Paths must neither contain \texttt{..} nor resolve outside the submission root. For delivery-view runs, the evaluator reads \texttt{manifest.json} plus \texttt{tasks/<task\_id>/} and uses the manifest's last preflight-passed submission. Selection depends only on contract checks and sequential numbering, never scores; attempts are not cherry-picked by performance.

\paragraph{Provenance and failure semantics.}
Each campaign records evaluator, wrapper, release, and capability-index hashes. Task sets, task-card hashes, and aggregation policy are frozen before scoring. \texttt{missing\_submission} means no submission; \texttt{invalid\_submission} means failed contract validation; \texttt{agent\_execution\_failure} means no scorable result after three executions. These statuses score zero on the relevant axes and remain in their denominators. \texttt{evaluator\_error} denotes an evaluation-side exception, not model inability: it is excluded from that axis's statistics and marks incompleteness.

\paragraph{Shared tools.}
The shared offline tools and cached weights include nnU-Net~\cite{supp-isensee2021}, PyTorch Connectomics~\cite{supp-lin2021pytc}, SegNeuron~\cite{supp-zhang2024segneuron}, MitoNet~\cite{supp-conrad2023}, OmniEM~\cite{supp-he2025omniem}, Cellpose~\cite{supp-stringer2021}, Fiji and ilastik~\cite{supp-schindelin2012,supp-berg2019}, SAM~2~\cite{supp-ravi2024sam2}, and MedSAM~\cite{supp-ma2024medsam}. Agents may use these tools or implement their own methods. All submissions use a common evaluator, normalization layer, and aggregation policy. Table~\ref{supp:tools} lists eight pretrained models, two frameworks, and six challenge architecture references. Weight sizes follow \texttt{model\_registry.yaml}.

\begin{table*}[t]
\centering\scriptsize
\setlength{\tabcolsep}{4pt}
\caption{Complete preinstalled tool and model inventory. Frameworks are code toolboxes; models have directly loadable weights. Challenge references provide architectures, not pretrained weights.}
\label{supp:tools}
\begin{tabularx}{\textwidth}{@{}p{2.7cm} p{1.35cm} X X p{2.05cm}@{}}
\toprule
Tool / reference & Type & Architecture & Original intended use & Pretrained weights\\
\midrule
nnU-Net~\cite{supp-isensee2021} & Framework & Self-configuring U-Net (CNN) & General biomedical segmentation pipeline & None; train per dataset\\
PyTorch Connectomics (PyTC)~\cite{supp-lin2021pytc} & Framework & 2D/3D CNN toolbox & Connectomics reconstruction: neurons and synapses & None\\
SegNeuron~\cite{supp-zhang2024segneuron} & Model + code & 3D CNN (U-Net-like) & Generalist neuron instance segmentation, zero-shot generalization & 154 MB\\
MitoNet v1~\cite{supp-conrad2023} & Model & Panoptic-DeepLab (CNN), empanada-dl inference & Generalist mitochondria instance segmentation & Approx. 100 MB; mini version also available\\
OmniEM v1~\cite{supp-he2025omniem} & Model & EM-DINO ViT-L encoder + multitask heads (Transformer) & General vEM: 2D/3D mitochondria segmentation, denoising, super-resolution & Approx. 2.8 GB\\
Cellpose cyto3~\cite{supp-stringer2021} & Model & 2D CNN (U-Net-like) & General cell / organelle segmentation & Approx. 130 MB\\
Cellpose nuclei~\cite{supp-stringer2021} & Model & 2D CNN & Nuclear segmentation & Approx. 30 MB\\
SAM 2~\cite{supp-ravi2024sam2} & Model & Hiera ViT (Transformer) & General 2D segmentation & Approx. 900 MB\\
MedSAM~\cite{supp-ma2024medsam} & Model & ViT-B (Transformer) & Medical-image 2D segmentation & Approx. 375 MB\\
ResNet-50~\cite{supp-he2016resnet} & Encoder & 2D CNN & Transfer-learning initialization for few-shot tasks & 98 MB; 2D pretraining\\
Challenge U-Net references $\times6$: CREMI neurons/clefts, FIB-25, MitoEM, AxonEM, NucMM-Z~\cite{supp-funke2016cremi,supp-takemura2015,supp-wei2020mitoem,supp-wei2021axonem,supp-lin2021nucmm} & Architec\-ture references & 3D U-Net (CNN) & Dataset-specific instance segmentation & None; train per dataset\\
\bottomrule
\end{tabularx}
\end{table*}

\section{Additional Cases and Scoring Validation}
\label{supp:evidence-checks}

\paragraph{Illustrative tasks.}
On the CREMI neuron instance task, Claude Code reports 454 neurons against 432 GT instances (5.09\% error), but instance partitioning remains inaccurate.
On Synapse178, all count comparisons use the complete $89\times8576\times7616$ query reference with 583 instances. Claude Code reports 30,996 instances, with a Pearson correlation of approximately 0.977 between instance volume and surface area; DSH reports 1,316 instances, with a corresponding correlation of approximately 0.990. Qwen reports 750 instances and has Instance F1 0.653 and distribution score 0.911; Codex reports 817, but has Instance F1 0.0016 and distribution score 0.436. Thus, proximity in count or high correlation alone does not establish faithful instances or distributions.

\paragraph{Scorer validation.}
We validate the instance scorer on a $4{\times}8{\times}16$ synthetic volume containing two equal-size objects. Identity gives PQ=1 and VI=0. Merging, splitting, deleting one object, and empty prediction reduce PQ to $1/3$, 0.6, $2/3$, and 0. Deleting one object while splitting the other preserves the count of two, but yields PQ=0.25 and VI=0.5, demonstrating count-error cancellation.

\paragraph{Scope of validation.}
These checks validate the implementation of selected scoring rules. Inter-expert agreement, canary specificity on natural predictions, and calibration of the full scoring rules have not been assessed. The case analyses do not estimate overall failure rates.

\section{Execution Behaviors and Expert Workflows}
\label{supp:execution-details}

\paragraph{Tool exploration and use attempts.}
\label{supp:tool-traces}
Coverage is counted once per configuration, task, and tool family across saved attempts. It includes active searches, availability checks, and use attempts, including failures and abandoned attempts. Task-prompt echoes, passive tool inventories, and environment-variable setup alone are excluded. Counts describe exploration and attempts, rather than verified execution or final adoption. The Other U-Net column includes task-specific U-Net training under the same counting rule.

\paragraph{Behavior coverage.}
\label{supp:behavior}
We inspect method metadata and standard output from the selected attempt, counting each task once per category. Plan changes require an implemented change to the analysis method; execution repairs require a fix for an identifiable failure. Result checks require substantive inspection of predictions, validation results, or measurements, beyond submission-format checks. Post-check corrections are changes to the method or output in response to problems found during result checks. Categories may overlap. Tool and behavior statistics cover different sets of attempts and cannot be combined to estimate adoption or repair-success rates. Missing or brief records do not establish that an action did not occur.

\paragraph{Expert workflow references.}
\label{supp:experts}
The comparison covers three experts' workflows on CREMI-A, Lucchi++, and Synapse178, with three workflow results per task. These tool-assisted analyses are distinct from the human annotations used as ground truth. CREMI workflows use neuron-specific models and LMC/WaterZ graph processing; Lucchi++ workflows use nnU-Net or 3D U-Net variants; Synapse178 workflows use nnU-Net or MNet with scale restoration and instance processing. Postprocessing includes component and cross-slice filtering as needed for each task.

The six-axis radar compares Segmentation, Reconstruction, Scalar Statistics, Distribution, Format, and Efficiency. Each axis averages the representative tasks it covers; uncovered axes are omitted. Human mean denotes the expert mean, and Human bound denotes the boundaries of the expert range, not a confidence interval or theoretical upper bound.

\begin{table*}[t]
\centering\scriptsize
\setlength{\tabcolsep}{3pt}
\caption{Positioning against representative benchmarks, split into two aligned panels for readability. Y: native support; P: partial or indirect support; --: unsupported. ``3D'' denotes volume grounding, ``Agent'' end-to-end agent evaluation, and ``Recon'' a reconstruction endpoint.}
\label{supp:benchmark-comparison}
\begin{tabularx}{\textwidth}{@{}p{3.15cm} X c c p{2.4cm} X@{}}
\toprule
Benchmark & Input modality & 3D & Agent & Recon & Scale and scope\\
\midrule
ScienceAgentBench~\cite{supp-chen2025scienceagent} & Paper data, tables, text, code & -- & Y & -- & Multidisciplinary data-driven discovery\\
BixBench~\cite{supp-mitchener2025} & Omics and biological data, notebooks & -- & Y & -- & Multistep computational biology\\
BioDSA-1K~\cite{supp-wang2025biodsa} & Biomedical tables and data & -- & Y & -- & Biomedical data science\\
BioAgent Bench~\cite{supp-fa2026} & Bioinformatics workflows and files & -- & Y & -- & RNA-seq, variant calling, metagenomics\\
MitoEM~\cite{supp-wei2020mitoem} & 3D EM voxels & Y & -- & Y: mitochondria instances & Large-scale mitochondria instance segmentation\\
MitoEM 2.0~\cite{supp-liu2025mitoem2} & 3D EM voxels & Y & -- & Y: mitochondria instances, size-stratified & 8-domain multimodal mitochondria instance segmentation\\
CREMI~\cite{supp-funke2016cremi} & 3D EM voxels & Y & -- & Y: neurons, synapses & Neuropil reconstruction\\
vEM-Bench & Raw 3D vEM voxels + metadata & Y & Y & Y: semantic, instance, topology & 235 tasks / 16 datasets / 4 modalities\\
\bottomrule
\end{tabularx}
\par\medskip
\begin{tabularx}{\textwidth}{@{}p{3.15cm} X X X@{}}
\toprule
Benchmark & Measurement fidelity & Evidence boundaries / refusal & Operational compliance\\
\midrule
ScienceAgentBench & P: program outputs & P: staged rubric & P: executability and cost\\
BixBench & P: analysis results & P: result interpretation & --\\
BioDSA-1K & P: analysis results & Y: evidence--conclusion consistency, unverifiable hypotheses & --\\
BioAgent Bench & P: workflow outputs & -- & Y: corrupted inputs, decoy files, prompt interference\\
MitoEM & -- & -- & --\\
MitoEM 2.0 & -- & -- & --\\
CREMI & -- & -- & --\\
vEM-Bench & Y: scalars, distributions, spatial relations & Y: computability, interpretability, correct refusal & Y: declared paths, canary overlap, efficiency\\
\bottomrule
\end{tabularx}
\end{table*}

\section{Metric-Usage Snapshot}
\label{supp:metric-survey}

The literature comparison in Figure 1 uses 1,906 vEM article records drawn from a PubMed and Europe PMC search covering 2006--2026. Title and abstract keywords identify vEM studies, including serial-section EM, SBF-SEM/SBEM, and FIB-SEM, and provide exploratory, multi-label coding of measurement-related terms. The benchmark survey covers 20 major public vEM benchmarks and resources, including reconstruction challenges and connectomics data resources.

The resulting snapshot contains 3,006 article-side metric-related mentions and 62 benchmark--metric records, with the latter deduplicated by benchmark identifier, category, and metric subtype. Records are grouped into segmentation, morphometry, counts and density, topology and spatial relations, and others. Each side is normalized by its own record total, not by the number of articles or benchmarks; a source may contribute multiple records. The comparison counts metric-related mentions in article titles and abstracts and evaluation metrics listed by benchmarks.

\begin{figure}[t]
\centering
\includegraphics[width=\linewidth]{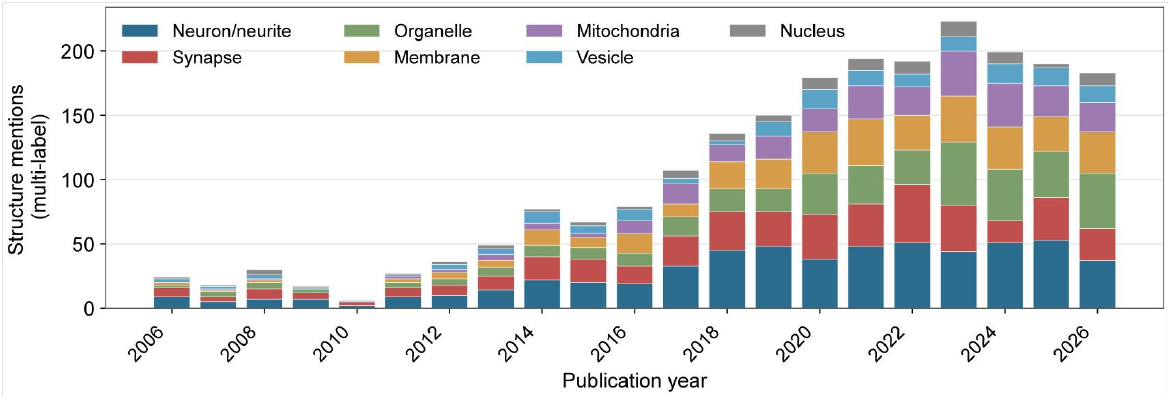}
\caption{\textbf{Yearly structure mentions in the vEM literature survey, 2006--2026.} Categories are coded from titles and abstracts; each article counts once per mentioned structure, so stacked totals are not unique article counts. Records without an explicit target structure and method-focused records with unspecified structures are excluded.}
\label{supp:literature-structures}
\end{figure}

Figure~\ref{supp:literature-structures} supplements this metric-usage comparison with yearly structure mentions from the archived literature-survey counts. It shows the structural coverage of the collected literature; categories may overlap within an article.

\section{Comparison with Related Benchmarks}
\label{supp:related}

Scientific-agent benchmarks extend evaluation to multistep analysis, hypothesis judgment, and robustness to damaged inputs~\cite{supp-chen2025scienceagent,supp-mitchener2025,supp-wang2025biodsa,supp-fa2026}. Their inputs are primarily tables, text, or prepared biological data, rather than raw volumes requiring reconstruction before physical measurement. Conversely, vEM benchmarks provide raw voxels, expert labels, and standardized reconstruction metrics~\cite{supp-wei2020mitoem,supp-liu2025mitoem2,supp-funke2016cremi}, but typically do not require an agent to connect reconstruction to measurement, statistics, and evidence-bounded conclusions or to determine when computation should be refused.

vEM-Bench differs in what it evaluates, not just task count. It separately tests execution, reconstruction accuracy, measurement fidelity, and support for conclusions. Reconstruction scores alone do not establish downstream scientific validity. Related benchmarks typically lack dedicated tests of volume-axis order, anisotropy, and physical scale. Recording each stage helps locate scientific failures that successful execution or an aggregate score can obscure.

\raggedbottom

\end{document}